\documentclass{article} % For LaTeX2e
\usepackage{iclr2027_conference,times}

\usepackage{amsmath,amsfonts,bm}

\def\eqref#1{equation~\ref{#1}}
\def\1{\bm{1}}

\DeclareMathAlphabet{\mathsfit}{\encodingdefault}{\sfdefault}{m}{sl}
\SetMathAlphabet{\mathsfit}{bold}{\encodingdefault}{\sfdefault}{bx}{n}

\usepackage{hyperref}
\usepackage{graphicx} % DO NOT CHANGE THIS
\usepackage{amsmath,amssymb}
\usepackage{xcolor}
\usepackage{multirow}
\usepackage{booktabs}
\usepackage{comment}
\usepackage{subcaption}
\usepackage{wrapfig}
\usepackage{placeins}
\usepackage{dblfloatfix}
\usepackage{placeins}
\usepackage{amsthm}
\newtheorem{proposition}{Proposition}
\newcommand{\abldiff}[2]{%
    #1\kern0.10em\raisebox{-0.26em}{\fontsize{9.2pt}{10pt}\selectfont #2}%
}

\title{Patterns Persist, Expressions Change: Long-Horizon Time-Series Forecasting via Temporal Pattern Deformation}

\author{Hao Liu$^{1}$, Lirui Deng$^{2}$, Chun Yang$^{1}$, Bowen Zhang$^{1}$\thanks{Corresponding author. Code: https://github.com/LH325/NSTime},  Xiaobin Zhu$^{1}$, Xucheng Yin$^{1}$ \\
	$^{1}$University of Science and Technology Beijing, $^{2}$Tsinghua University \\
	\texttt{D202410441@xs.ustb.edu.cn}, \texttt{dlr18@mails.tsinghua.edu.cn}, \\
	\texttt{chunyang@ustb.edu.cn}, \texttt{bowenzhang@ustb.edu.cn}, \\
	\texttt{zhuxiaobin@ustb.edu.cn}, \texttt{xuchengyin@ustb.edu.cn} \\
}

\iclrfinalcopy
\begin{document}

\maketitle

\begin{abstract}
	Long-horizon forecasting implicitly relies on temporal patterns observed in history remaining informative beyond the observed window. Under structured non-stationarity, recurring patterns may remain informative even as their future expressions change in amplitude, phase, and cross-channel temporal alignment. We term this variation \textbf{temporal pattern deformation}. Existing methods model related phenomena through statistical shifts, spectral variation, latent dynamics, or future phase evolution. We focus on structured second-order non-stationarity arising when amplitude--phase modulation makes the variance or fixed-lag autocovariance depend on cycle position. We introduce \textbf{NSTime}, which applies a recursive moving-average decomposition to form a smoothed background and a hierarchy of detail residuals. Each detail residual is represented by an amplitude--phase component and a residual component. Continuous Circular Temporal Generators (CCTG) map historical and forecast time points onto shared differentiable cyclic coordinates, with learned channel offsets representing persistent channel-level temporal shifts. Along these coordinates, the AM--PM Non-Stationary Forecasting (NSF) module evaluates learned amplitude and phase fields over the historical and forecast intervals, while a residual path captures dynamics beyond the amplitude--phase formulation. Across 11 benchmarks, NSTime ranks first in 16 of 22 dataset--metric comparisons, including ties, and in the top two in 19.
\end{abstract}

\section{Introduction}

\begin{wrapfigure}[14]{r}{0.54\columnwidth}
	\centering
	\vspace{-1.7\baselineskip}
	\includegraphics[width=\linewidth]{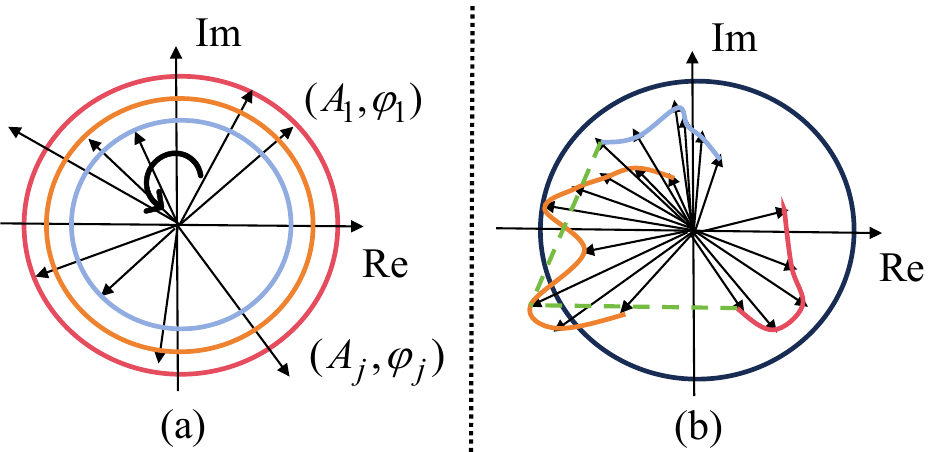}
	\caption{
	(a) Polar representation: radius encodes amplitude and angle encodes phase. (b) Temporal pattern deformation through amplitude fluctuations and phase shifts along the cycle.
	}
	\label{principle}
	\vspace{-0.6\baselineskip}
\end{wrapfigure}
Time-series forecasting underpins many real-world applications, including energy systems~\cite{energy}, traffic management~\cite{traffic}, climate monitoring, and industrial control~\cite{industrial}, among others. Long-horizon forecasting implicitly relies on temporal patterns observed in history remaining informative beyond the input window. Under structured non-stationarity, recurring patterns may persist even as their expressions change in amplitude, phase, or cross-channel alignment. The forecasting challenge is therefore not always to discover a new pattern,
but to predict how a recurring pattern will be re-expressed beyond the observed window.

Existing work addresses non-stationarity from several complementary perspectives. Statistical-alignment methods normalize instance statistics or
estimate distribution shifts between input and output windows~\cite{revin,dishts}. Latent-dynamics methods model time-varying evolution in learned state
spaces~\cite{koopa}. Temporal--frequency methods stabilize temporal variation or emphasize spectral shifts~\cite{tnon}. Preservation-aware approaches restore
or retain non-stationary information for dependency modeling~\cite{liu2022non,timebridge}.
These methods characterize non-stationarity through changing statistics, latent dynamics, spectral variation, or dependency structure. Recent work further models dynamical phase evolution and generates future phase trajectories~\cite{pulse}. However, these studies provide limited analysis of how non-stationary components can be explicitly constructed and how they influence forecasts. When a model inadequately captures such variations, its forecasts may misestimate peak magnitudes, peak timing, or relative delays between channels.

% NSTime complements these perspectives by modeling recurring temporal structure together with time-varying amplitude and phase over the forecast horizon.

As illustrated in Fig.~\ref{principle}(a), an oscillatory component admits a polar representation in the complex plane, with radial magnitude encoding amplitude and angular position encoding total phase. Figure~\ref{principle}(b) illustrates \textbf{temporal pattern deformation}: time-varying amplitude and phase change the magnitude and timing of a recurring pattern relative to a fixed cyclic reference, deforming its trajectory. When this amplitude--phase modulation makes the component's variance or fixed-lag autocovariance depend on cycle position, the deformation exhibits \emph{structured second-order non-stationarity}. This view links the geometric deformation of recurring patterns to changes in their second-order statistics, motivating explicit amplitude--phase modeling. This perspective has a direct interpretation in real-world forecasting. In daily urban traffic, for example, the morning--evening rush-hour profile may remain recognizable across days, while the morning peak may become higher on a rainy day, occur later during a holiday, or appear with different delays across neighboring roads. At the level of this conceptual representation, these changes correspond to amplitude deformation, phase deformation, and channel-specific phase variation, respectively.

Real-world series also contain slow background dynamics, variation at multiple temporal scales, and abrupt or non-cyclic changes. To model temporal pattern deformation, we apply amplitude--phase modulation (AM--PM) to the detail residuals produced by a recursive moving-average decomposition. Time-varying amplitude and phase model the future expression of components with recurring
cyclic organization, while a residual neural predictor handles dynamics beyond the AM--PM prior. In this way, NSTime represents recurring temporal organization while extrapolating its time-varying future expression.

Based on this formulation, we propose \textbf{NSTime}, a hierarchical
framework organized by decomposition level and modeling role. NSTime forms a
smoothed background and detail residuals at successive decomposition levels,
and represents each detail residual with an AM--PM component and a residual
branch. Each detail branch combines an AM--PM Non-Stationary Forecasting (NSF)
module with Continuous Circular Temporal Generators (CCTG), which place the
historical and forecast intervals on shared differentiable cyclic coordinates
with persistent channel-level offsets and fractional temporal shifts. CCTG specify the cyclic locations, NSF represents amplitude and phase variation along them, and the residual predictor captures the remaining dynamics.

Our main contributions are as follows:
\begin{itemize}
	
	\item We characterize temporal pattern deformation as a forecasting regime
	where recurring temporal structure remains informative while its amplitude,
	phase, or cross-channel temporal alignment changes.
	
	\item We propose NSTime, which hierarchically models a slow background and
	detail residuals. NSF models time-varying amplitude and phase in each detail
	branch, while a residual predictor captures the remaining dynamics.
	
	\item We introduce CCTG, which map historical and forecast positions onto
	shared continuous cyclic coordinates through circular interpolation and
	persistent channel-level offsets.
	
	\item We compare NSTime with ten baselines on 11 multivariate forecasting
	benchmarks and examine how its gains vary with amplitude and phase drift.
\end{itemize}

\section{Related Work}
\label{sec:related}

\subsection{Decomposition for Time-Series Forecasting}
Time-series forecasting has been approached with recurrent and gated
models~\cite{rnn,pgn}, Transformer architectures~\cite{crossformer,enhancing,adversarial},
and patch- or channel-centric representations such as
PatchTST~\cite{patchtst}, iTransformer~\cite{transformer}, and
CSFormer~\cite{csformer}. Despite these advances, dynamics at different
temporal scales can remain entangled, motivating decomposition-based
modeling~\cite{times2d}. Classical methods such as STL~\cite{stl} and
MSTL~\cite{mstl} separate trend, seasonal components, and residual variation.
Neural forecasters further incorporate progressive decomposition, exponential
smoothing, frequency-domain representations, or basis expansion, including
Autoformer~\cite{autoformer}, FEDformer~\cite{fedformer},
ETSformer~\cite{etsformer}, N-BEATS~\cite{nb}, and DLinear~\cite{are}.
TimeMixer~\cite{timemixer} mixes decomposed components across sampling scales,
while TimeMixer++~\cite{timemixerpp} jointly explores temporal scales and
frequency resolutions. These methods separate components, scales, or representation spaces, but
typically leave how persistent patterns change beyond the observed window implicit. NSTime instead applies amplitude--phase forecasting to the detail
residuals formed at successive stages of a recursive moving-average decomposition.

\subsection{Forecasting under Non-Stationarity}
Existing methods address non-stationarity by transforming the observed series
or its representation. RevIN~\cite{revin} normalizes instance statistics and
reverses the transformation at the output, while Dish-TS~\cite{dishts}
estimates input- and output-space distributions to alleviate distribution
shift. Non-Stationary Transformers~\cite{liu2022non} combine series
stationarization with de-stationary attention. FAN~\cite{frequency} extracts
dominant Fourier components and predicts their input--output discrepancy,
whereas DTAF~\cite{tnon} couples temporal stabilization with frequency
differencing. Koopa~\cite{koopa} separates time-varying and time-invariant
dynamics through Koopman predictors, and TimeBridge~\cite{timebridge}
stabilizes short-term variation while preserving long-term non-stationarity
for cross-variable cointegration. Recent work further models dynamical phase evolution and generates future
phase trajectories~\cite{pulse}. NSTime models related non-stationary variation
through amplitude and phase fields defined over recursively decomposed detail residuals.

\subsection{Temporal Pattern Evolution in Forecasting}
Existing work captures temporal structure through cyclic, phase-aligned, and
spectral representations. CycleNet~\cite{cyclenet} learns recurrent cycles,
AlignTime~\cite{aligntime} aligns samples by dominant-period phase, and
TQNet~\cite{tqnet} and TimesNet~\cite{timesnet} model periodic structure through
shifted queries and period-specific representations. FEDformer~\cite{fedformer},
FiLM~\cite{film}, FITS~\cite{fits}, and FAN~\cite{frequency} exploit spectral
structure through decomposition, projection, interpolation, or dominant
frequency extraction, while PULSE~\cite{pulse} explicitly predicts future
phase evolution. These methods provide complementary treatments of cyclic
structure, phase variation, and spectral change. NSTime jointly models
amplitude and phase variation over shared continuous coordinates for each
detail residual.

\section{Method}
\label{sec:method}

\subsection{Modeling Temporal Pattern Deformation}
\label{sec:formulation}

Given a multivariate history
$\mathbf{X}\in\mathbb{R}^{S\times C}$, we aim to forecast the future
sequence $\widehat{\mathbf{Y}}\in\mathbb{R}^{P\times C}$. Motivated by
the geometric amplitude--phase view in Fig.~\ref{principle}, we
characterize temporal pattern deformation as a change in how a recurring
temporal pattern is expressed rather than its disappearance.
For a cyclic component, this distinction gives rise to two limiting
regimes. The stable regime has time-invariant amplitude and phase. In the
evolving regime, the same underlying oscillation is 
\begin{figure*}[h]
	\centering
	\includegraphics[width=\textwidth]{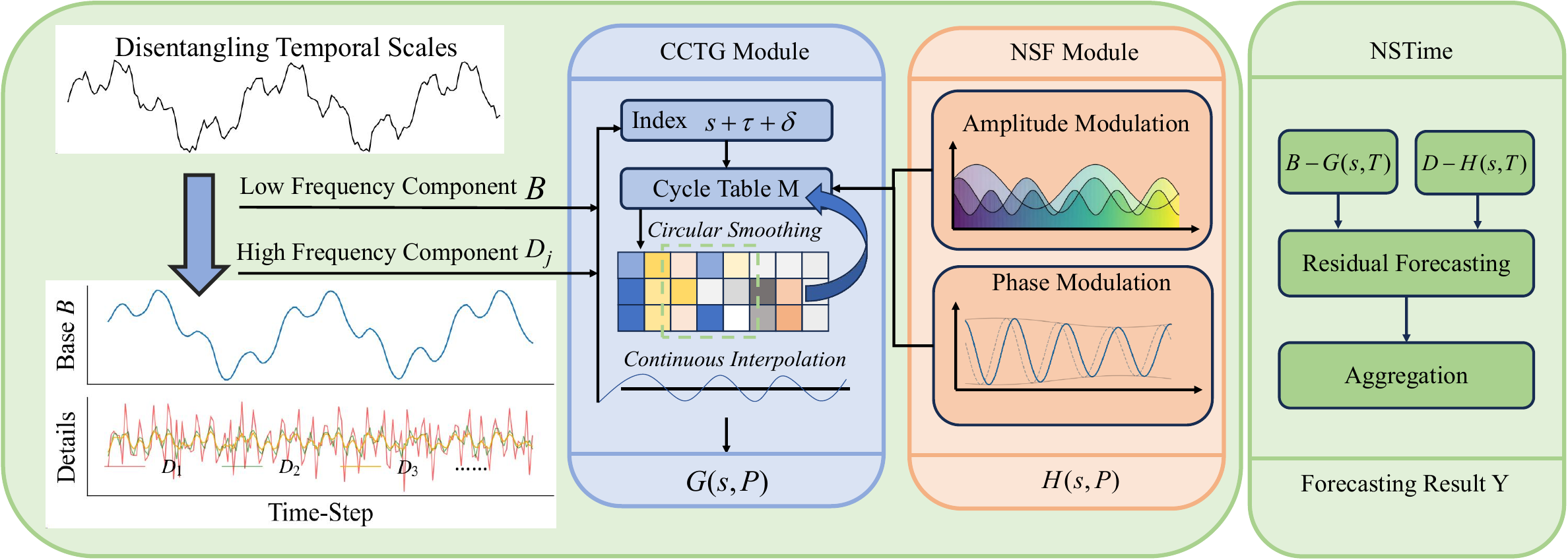} 
	\caption{Overview of NSTime. The input is decomposed into a smoothed background and detail residuals at successive decomposition levels. Continuous Circular Temporal Generators establish shared differentiable cyclic coordinates, and the AM--PM forecasting module evaluates learned amplitude and phase fields for each detail residual.} 
	\label{overview}
\end{figure*}
re-expressed through
time-varying amplitude and phase, which can be formulated as:
\begin{equation}
	\begin{aligned}
		x_c^{\mathrm{stable}}(t)
		&= A_c\cos(\omega t+\phi_c)+\epsilon_c(t),\\
		x_c^{\mathrm{evolving}}(t)
		&= A_c(t)\cos\!\bigl(\omega t+\phi_c(t)\bigr)+\epsilon_c(t),
	\end{aligned}
	\label{eq:stable_evolving}
\end{equation}
where $\omega$ defines the reusable temporal structure of this component, while
$A_c(t)$ and $\phi_c(t)$ determine its channel-specific expression over time.
Because $\phi_c(t)$ is channel specific, relative phase differences across
channels also encode changes in cross-channel alignment. The stable regime is
recovered when $A_c(t)\equiv A_c$ and $\phi_c(t)\equiv\phi_c$, and
$\epsilon_c(t)$ captures dynamics outside the amplitude--phase representation.

Time-varying modulation alone does not determine stationarity. Under the random-phase construction in Appendix~\ref{app:theory}, constant amplitude with an affine phase displacement is a stationary special case, whereas modulation that induces time-dependent second-order statistics corresponds to a structured non-stationary regime.

Eq.~\ref{eq:stable_evolving} separates a fixed carrier from its time-varying amplitude and phase modulation for a single cyclic component. To accommodate real-world series with slow background evolution, cyclic variation at multiple decomposition levels, and
non-cyclic dynamics, we extend this view as:
\begin{equation}
	x_c(t)
	=
	g_c^{(B)}(t)
	+
	\sum_{j=1}^{J}
	A_{j,c}(t)
	\cos\bigl(\omega_j t+\phi_{j,c}(t)\bigr)
	+
	\epsilon_c(t),
	\label{eq:multiscale_motivation}
\end{equation}
where $g_c^{(B)}$ denotes the slowly varying background, each summand models
cyclic structure associated with decomposition level $j$ and its time-varying
expression, and $\epsilon_c(t)$ absorbs residual dynamics such as abrupt or
non-cyclic changes. The learned amplitude and phase are forecasting variables
rather than uniquely identified physical quantities. Their ambiguity is
constrained through the decomposition hierarchy, shared cyclic coordinates,
and smooth generator fields.

\textbf{Second-order Motivation.}
For a cyclic term in Eq.~\ref{eq:multiscale_motivation}, let
$h(t)=A(t)\cos\!\bigl(\omega t+\phi(t)+\Theta\bigr)$, where
$A(t)\geq 0$ and $\phi(t)$ are deterministic and a single random phase
$\Theta\sim\mathrm{Unif}[0,2\pi)$ is shared across time. Averaging over
$\Theta$ gives zero mean and
\begin{equation}
\begin{aligned}
	\operatorname{Var}[h(t)] &= \tfrac12 A(t)^2,\\
	\operatorname{Cov}\bigl(h(t),h(t+\tau)\bigr)
	&= \tfrac12 A(t)A(t+\tau)
	\cos\bigl(\omega\tau+\Delta_\tau\phi(t)\bigr),
\end{aligned}
\end{equation}
where $\Delta_\tau\phi(t)=\phi(t+\tau)-\phi(t)$.

We use \emph{structured second-order non-stationarity} to describe the
regime in which amplitude or phase modulation around a fixed carrier
causes the variance or the covariance at some fixed nonzero lag to
depend on $t$. Since the mean is zero in this construction, either
change constitutes a departure from wide-sense stationarity. For
example, when $A(t)\equiv A_0$ and $\phi(t)=bt+\phi_0$, the covariance
reduces to $\tfrac12 A_0^2\cos((\omega+b)\tau)$ and depends only on the
lag. Appendix~\ref{app:theory} gives the exact stationarity criterion.

For a predicted component $\widehat h(t)$ on the same carrier and
with the same random phase $\Theta$, suppressing the time index gives:
\begin{equation}
\mathbb{E}_{\Theta}\!\left[(\widehat h-h)^2\right]
= \tfrac12(\widehat A-A)^2
+ \widehat A A\bigl[1-\cos(\widehat\phi-\phi)\bigr].
\label{eq:component_error}
\end{equation}
The first term measures amplitude mismatch. The second measures circular
phase mismatch, scaled by the product of the predicted and true amplitudes.
This decomposition motivates predicting both fields on shared future
cyclic coordinates and evaluating amplitude and circular phase errors
separately.

\noindent\textbf{NSTime Framework.}
Fig.~\ref{overview} realizes this prior through three coupled components.
Recursive moving-average decomposition forms a smoothed background and a
hierarchy of detail residuals. Continuous Circular Temporal Generators (CCTG)
place history and forecast on shared continuous cyclic coordinates, and the
AM--PM Non-Stationary Forecasting (NSF) module represents amplitude and phase
variation along them. A lightweight residual predictor models variation outside the structured path, while learned channel-wise gates control the structured path's contribution at each decomposition level. The decomposition, CCTG interpolation, AM--PM component, and gated residual reconstruction correspond to
Eqs.~\ref{eq:decomp}--\ref{eq:decomp_identity},
Eqs.~\ref{eq:cyclic_coordinate}--\ref{eq:circular_interp},
Eq.~\ref{eq:ampm}, and
Eqs.~\ref{eq:residual_input}--\ref{eq:detail_recon}, respectively.

\subsection{Recursive Decomposition}
\label{sec:decomp}

Starting from $\mathbf{T}_0=\mathbf{X}$, NSTime recursively applies a
channel-wise moving average:
\begin{equation}
	\begin{aligned}
		\mathbf{T}_j
		&=
		\operatorname{MA}_{k}
		\!\left(\mathbf{T}_{j-1}\right),\\
		\mathbf{D}_j
		&=
		\mathbf{T}_{j-1}-\mathbf{T}_j,
		\qquad j=1,\ldots,J,
	\end{aligned}
	\label{eq:decomp}
\end{equation}
where $\operatorname{MA}_{k}(\cdot)$ denotes a channel-wise moving average
with window size $k$~\cite{autoformer}. Repeated smoothing produces detail
residuals at successive decomposition levels. The final smoothed component
$\mathbf{T}_J$ forms the background component:
\begin{equation}
	\mathbf{B}=\mathbf{T}_J.
	\label{eq:background}
\end{equation}
Each $\mathbf{D}_j$ contains the variation removed at decomposition stage
$j$. Because every detail component is defined residually, the decomposition
is exact:
\begin{equation}
	\mathbf{X}
	=
	\mathbf{B}
	+
	\sum_{j=1}^{J}\mathbf{D}_j.
	\label{eq:decomp_identity}
\end{equation}
At each decomposition level, a channel-wise gate controls the contribution of the AM--PM path, while a residual predictor captures the remaining dynamics.

\subsection{Continuous Circular Temporal Generators}
\label{sec:cyclegen}

For a sequence window starting at temporal coordinate $s$, CCTG maps each
timestamp and channel to a continuous circular coordinate. At decomposition
level $j$, for each field $q\in\{A,\phi\}$, we define:
\begin{equation}
	\mathbf{U}_j^{(q)}(s,T)_{\tau,c}
	=
	s+\tau+\delta_{j,c}^{(q)},
	\quad
	\tau=0,\ldots,T-1,
	\label{eq:cyclic_coordinate}
\end{equation}
where $T$ is the queried interval length and
$\delta_{j,c}^{(q)}\in\mathbb{R}$ is a learnable channel-specific offset.
At each decomposition level, the amplitude and phase generators learn
separate channel-specific offsets $\delta_{j,c}^{(q)}$. The fractional
part $\alpha$ of the shifted cyclic coordinate determines the interpolation
weights $1-\alpha$ and $\alpha$ for the two adjacent table entries.
The interpolated field value is piecewise differentiable with respect to
$\delta_{j,c}^{(q)}$, enabling the model to learn fractional-sample shifts
through backpropagation. After training, the offsets remain fixed, and
each field yields the same value across windows at the same cyclic
position modulo $L$ for a given level and channel. For
each field type $q\in\{A,\phi\}$, CCTG maintains a learnable table
defined over a length-$L$ circular temporal domain:
\begin{equation}
	\widetilde{\mathbf{M}}_j^{(q)}
	\in\mathbb{R}^{L\times C},
	\quad
	q\in\{A,\phi\}.
	\label{eq:circular_table}
\end{equation}
Its temporal indices are interpreted modulo $L$, making positions $k$ and
$k+L$ equivalent and treating the two ends of the table as adjacent. The
table therefore represents a closed temporal coordinate rather than a finite
linear sequence. Given
$u=\mathbf{U}_j^{(q)}(s,T)_{\tau,c}$, we wrap it onto $[0,L)$:
\begin{equation}
	\bar{u}
	=
	u-L\left\lfloor\frac{u}{L}\right\rfloor.
	\label{eq:circular_mod}
\end{equation}
Let
\begin{equation}
	k_0=\lfloor\bar{u}\rfloor,
	\quad
	k_1=(k_0+1)\bmod L,
	\quad
	\alpha=\bar{u}-k_0.
	\label{eq:interp_indices}
\end{equation}
The field value is obtained by circular linear interpolation:
\begin{equation}
	G_j^{(q)}(s,T)_{\tau,c}
	=
	(1-\alpha)
	\widetilde{\mathbf{M}}_{j,k_0,c}^{(q)}
	+
	\alpha
	\widetilde{\mathbf{M}}_{j,k_1,c}^{(q)}.
	\label{eq:circular_interp}
\end{equation}

CCTG coincides with discrete circular lookup at integer coordinates, while
providing continuous, piecewise-differentiable access at fractional
coordinates. It therefore represents fractional temporal shifts without
abrupt index transitions. The learned offsets provide persistent, channel-specific shifts of the amplitude and phase fields. Each generator retains $L$ circular table positions and adds one offset per channel, enabling continuous, piecewise-differentiable retrieval at fractional coordinates. The resulting field is $L$-periodic rather than an
arbitrary nonperiodic evolution. Residual branches handle departures from this cyclic prior. 

% Factorization, smoothing, and the exact periodicity argument are provided in Appendix~\ref{app:theory}.

\subsection{AM--PM Non-Stationary Forecasting}
\label{sec:ampm}

At decomposition level $j$, NSF evaluates the amplitude field as:
\begin{equation}
	\mathbf{A}_j(s,T)
	=
	\operatorname{Softplus}
	\!\left(
	G_j^{(A)}(s,T)
	\right),
	\label{eq:amplitude_field}
\end{equation}
which provides a smooth non-negative amplitude parameterization. Softplus is
used for smooth gradients. The non-negativity convention avoids a redundant
sign--phase representation, since a negative amplitude can be written as a
positive amplitude with a $\pi$ phase shift. ReLU provides an alternative
non-negative parameterization but is non-differentiable at zero. The
corresponding total phase is defined
element-wise as:
\begin{equation}
	\boldsymbol{\Phi}_j(s,T)_{\tau,c}
	=
	\omega_j(s+\tau)
	+
	G_j^{(\phi)}(s,T)_{\tau,c},
	\label{eq:phase_field}
\end{equation}
$\tau=0,\ldots,T-1,$ where
\begin{equation}
	\omega_j
	=
	\frac{2\pi m_j}{L},
	\qquad
	m_j\in\mathbb{N},
	\label{eq:carrier_frequency}
\end{equation}
is the carrier frequency associated with decomposition level $j$. The integer harmonic
$m_j$ makes the carrier compatible with the length-$L$ circular coordinate.
Here, $G_j^{(\phi)}$ is a real-valued phase-displacement field
without explicit wrapping to $[-\pi,\pi]$.
The cosine makes phase values equivalent modulo $2\pi$,
while temporal $L$-periodicity follows from the circular fields
and $\omega_j L = 2\pi m_j$.

The AM--PM realization at decomposition level $j$ is:
\begin{equation}
	\mathbf{H}_j(s,T)
	=
	\mathbf{A}_j(s,T)
	\odot
	\cos\!\left(
	\boldsymbol{\Phi}_j(s,T)
	\right),
	\label{eq:ampm}
\end{equation}
where $\odot$ denotes element-wise multiplication. The historical and future
components are evaluations of the same cyclic field over consecutive
coordinate intervals:
\begin{equation}
	\mathbf{H}_j^{\mathrm{in}}
	=
	\mathbf{H}_j(s,S),
	\,\,\,
	\mathbf{H}_j^{\mathrm{out}}
	=
	\mathbf{H}_j\!\left((s+S)\bmod L,P\right).
	\label{eq:h_in_out}
\end{equation}
CCTG parameterizes amplitude and phase by
continuous cyclic position. NSF evaluates these fields over the
future interval and directly synthesizes the component used in
Eq.~\ref{eq:detail_recon}. Under the random-phase analysis in
Section~\ref{sec:formulation}, this parameterization can produce cycle-position-dependent variance or fixed-lag autocovariance.

\subsection{Background and Residual Forecasting}
\label{sec:residual_forecasting}

The background branch follows the same history--forecast coordinate
alignment. Let $G^{(B)}$ denote a background CCTG with its own learnable
circular table and channel offsets. Its historical and future templates are:
\begin{equation}
	\mathbf{C}_B^{\mathrm{in}}
	=
	G^{(B)}(s,S),
	\,\,\,
	\mathbf{C}_B^{\mathrm{out}}
	=
	G^{(B)}\!\left((s+S)\bmod L,P\right).
	\label{eq:base_templates}
\end{equation}
NSTime removes the historical template, forecasts its deviation, and restores
the corresponding future template:
\begin{equation}
	\widehat{\mathbf{B}}
	=
	F_B\!\left[
	\left(
	\mathbf{B}
	-
	\mathbf{C}_B^{\mathrm{in}}
	\right)^\top
	\right]^\top
	+
	\mathbf{C}_B^{\mathrm{out}},
	\label{eq:base_pred}
\end{equation}
where
$F_B:\mathbb{R}^{C\times S}\rightarrow\mathbb{R}^{C\times P}$
is a lightweight forecasting head. This residualized formulation prevents
the predictor from repeatedly relearning the background template at every
forecast origin. At each decomposition level, a learned channel-wise gate determines the global
contribution of the structured AM--PM path:
\begin{equation}
	\boldsymbol{\lambda}_j
	=
	\sigma(\mathbf{g}_j),
	\quad
	\boldsymbol{\lambda}_j\in(0,1)^C,
	\label{eq:gate}
\end{equation}
where $\boldsymbol{\lambda}_j$ is broadcast over the temporal dimension. The
historical variation not explained by the gated AM--PM component is:
\begin{equation}
	\mathbf{R}_j
	=
	\mathbf{D}_j
	-
	\boldsymbol{\lambda}_j
	\odot
	\mathbf{H}_j^{\mathrm{in}}.
	\label{eq:residual_input}
\end{equation}
A lightweight residual predictor then extrapolates this unexplained component:
\begin{equation}
	\widehat{\mathbf{D}}_j
	=
	\boldsymbol{\lambda}_j
	\odot
	\mathbf{H}_j^{\mathrm{out}}
	+
	\rho_j
	F_{\mathrm{R},j}
	\!\left(
	\mathbf{R}_j^\top
	\right)^\top,
	\label{eq:detail_recon}
\end{equation}
where $\rho_j$ is a learned scale controlling the global contribution
of the residual predictor
$F_{\mathrm{R},j}:
\mathbb{R}^{C\times S}\rightarrow\mathbb{R}^{C\times P}$.
The gate learns a global weight for each level and channel and remains fixed across input windows after training. The residual branch provides history-conditioned corrections for variation not represented by the AM--PM prior. The final forecast is reconstructed by adding the predicted background
and all predicted detail components following Eq.~\ref{eq:decomp_identity}. Additional model-specification details are provided in Appendix~\ref{app:theory}.

\section{Experiments}
\noindent\textbf{Datasets.}
Our main comparison covers 11 multivariate forecasting benchmarks, including four ETT variants~\cite{informer}, Weather~\cite{autoformer}, Electricity, Solar~\cite{solar}, and four PEMS datasets~\cite{PEMS}. We use a history of $S=96$ steps and forecast
$P\in\{96,192,336,720\}$ steps for ETT, Weather, Electricity, and Solar,
and $P\in\{12,24,48,96\}$ steps for PEMS.

\noindent\textbf{Baselines.}
We compare NSTime with Koopa~\cite{koopa}, TimeBridge~\cite{timebridge},
DTAF~\cite{tnon}, TimeMosaic~\cite{timemosaic}, RAFT~\cite{raft},
S-Mamba~\cite{smamba}, CycleNet~\cite{cyclenet},
iTransformer~\cite{transformer}, DLinear~\cite{are}, and
Crossformer~\cite{crossformer}. Additional details on baseline selection are provided in
Appendix~\ref{base}.

\noindent\textbf{Additional Experimental Details.}
Appendices~\ref{app:protocol_results}--\ref{app:efficiency_visual} provide
the experimental protocol, full benchmark and few-shot results, extended
ablations, efficiency, and stability.

\begin{table*}[htbp]
	\centering
	\caption{\textbf{Comparison results.} Average forecasting performance over four horizons. Bold/underlined
		marks best/second-best. Per-horizon results are reported in Appendix~\ref{fullcomparative},
		Table~\ref{all_results}.}
	\label{long}%
	\scalebox{0.465}{
		\begin{tabular}{c|cc|cc|cc|cc|cc|cc|cc|cc|cc|cc|cc}
			\toprule
			& \multicolumn{2}{c|}{NSTime$_{\mathrm{Ours}}$}
			& \multicolumn{2}{c|}{DTAF$_{2026}$}
			& \multicolumn{2}{c|}{TimeMosaic$_{2026}$}
			& \multicolumn{2}{c|}{TimeBridge$_{2025}$}
			& \multicolumn{2}{c|}{RAFT$_{2025}$}
			& \multicolumn{2}{c|}{S-Mamba$_{2025}$}
			& \multicolumn{2}{c|}{CycleNet$_{2024}$}
			& \multicolumn{2}{c|}{iTransformer$_{2024}$}
			& \multicolumn{2}{c|}{Koopa$_{2023}$}
			& \multicolumn{2}{c|}{DLinear$_{2023}$}
			& \multicolumn{2}{c}{Crossformer$_{2023}$} \\
			\midrule
			& MSE & MAE
			& MSE & MAE
			& MSE & MAE
			& MSE & MAE
			& MSE & MAE
			& MSE & MAE
			& MSE & MAE
			& MSE & MAE
			& MSE & MAE
			& MSE & MAE
			& MSE & MAE \\
			\midrule
			ETTh1 & \textbf{0.419} & 0.426 & 0.431 & \textbf{0.422} & \underline{0.425} & \underline{0.424} & 0.439 & 0.434 & 0.428 & 0.433 & 0.455 & 0.450 & 0.445 & 0.446 & 0.454 & 0.448 & 0.454 & 0.446 & 0.446 & 0.443 & 0.529 & 0.522 \\
			\midrule
			ETTh2 & \underline{0.371} & 0.400 & 0.374 & \underline{0.393} & \textbf{0.363} & \textbf{0.387} & 0.375 & 0.398 & 0.382 & 0.410 & 0.381 & 0.405 & 0.386 & 0.407 & 0.383 & 0.407 & 0.389 & 0.412 & 0.523 & 0.494 & 0.942 & 0.684 \\
			\midrule
			ETTm1 & \textbf{0.366} & 0.392 & 0.385 & \underline{0.383} & 0.381 & \textbf{0.381} & 0.384 & 0.391 & 0.381 & 0.400 & 0.398 & 0.405 & \underline{0.379} & 0.396 & 0.407 & 0.410 & 0.394 & 0.405 & 0.403 & 0.407 & 0.513 & 0.495 \\
			\midrule
			ETTm2 & \textbf{0.265} & \textbf{0.312} & 0.279 & 0.320 & 0.273 & \underline{0.314} & 0.279 & 0.319 & 0.281 & 0.330 & 0.288 & 0.332 & \underline{0.269} & 0.319 & 0.288 & 0.332 & 0.282 & 0.327 & 0.350 & 0.401 & 0.757 & 0.611 \\
			\midrule
			Electricity & \textbf{0.167} & \textbf{0.260} & 0.195 & 0.278 & 0.187 & 0.279 & 0.175 & 0.265 & 0.175 & 0.272 & 0.170 & 0.265 & \underline{0.169} & \underline{0.262} & 0.178 & 0.270 & 0.190 & 0.284 & 0.212 & 0.300 & 0.244 & 0.334 \\
			\midrule
			Solar & \textbf{0.202} & \underline{0.253} & 0.271 & 0.277 & 0.240 & 0.270 & 0.233 & \textbf{0.244} & 0.301 & 0.303 & 0.240 & 0.273 & \underline{0.210} & 0.261 & 0.233 & 0.262 & 0.255 & 0.287 & 0.330 & 0.401 & 0.641 & 0.639 \\
			\midrule
			Weather & \textbf{0.241} & \underline{0.270} & 0.256 & 0.272 & 0.251 & \textbf{0.267} & 0.254 & 0.271 & 0.270 & 0.309 & 0.251 & 0.276 & \underline{0.243} & 0.271 & 0.258 & 0.278 & 0.245 & 0.272 & 0.265 & 0.317 & 0.259 & 0.315 \\
			\midrule
			PEMS03 & \textbf{0.104} & \textbf{0.212} & 0.224 & 0.308 & 0.175 & 0.275 & 0.167 & 0.267 & 0.144 & 0.230 & 0.122 & 0.228 & 0.125 & 0.233 & \underline{0.113} & \underline{0.222} & 0.180 & 0.278 & 0.262 & 0.357 & 0.169 & 0.282 \\
			\midrule
			PEMS04 & \textbf{0.098} & \textbf{0.206} & 0.297 & 0.355 & 0.215 & 0.304 & 0.185 & 0.287 & 0.104 & \underline{0.210} & \underline{0.103} & 0.211 & 0.128 & 0.242 & 0.111 & 0.221 & 0.167 & 0.275 & 0.261 & 0.351 & 0.209 & 0.314 \\
			\midrule
			PEMS07 & \textbf{0.088} & \textbf{0.188} & 0.238 & 0.308 & 0.169 & 0.266 & 0.181 & 0.271 & 0.094 & \underline{0.193} & \underline{0.089} & \textbf{0.188} & 0.113 & 0.214 & 0.101 & 0.204 & 0.143 & 0.250 & 0.329 & 0.396 & 0.235 & 0.315 \\
			\midrule
			PEMS08 & \textbf{0.126} & \textbf{0.216} & 0.299 & 0.342 & 0.220 & 0.297 & 0.226 & 0.299 & 0.151 & 0.234 & \underline{0.148} & \underline{0.224} & 0.150 & 0.246 & 0.150 & 0.226 & 0.192 & 0.292 & 0.379 & 0.416 & 0.268 & 0.307 \\
			\bottomrule
	\end{tabular}}
\end{table*}
\subsection{Comparative Results}
Table~\ref{long} reports MSE and MAE averaged over four horizons. Counting ties, NSTime ranks first in 16 of 22 dataset--metric comparisons and in the top two in 19. NSTime achieves the lowest MSE on 10 of 11 datasets and ranks in the top two for both metrics on eight. It also achieves the lowest MAE on ETTm2, Electricity, and all four PEMS datasets. On PEMS07, it shares first place in MAE with S-Mamba.

Using the averages displayed in Table~\ref{long}, NSTime reduces MSE
relative to the best baseline by $8.0\%$ on PEMS03, $4.9\%$ on PEMS04,
and $14.9\%$ on PEMS08. On Solar, NSTime reduces MSE by $3.8\%$ relative
to CycleNet, while TimeBridge achieves a lower MAE. NSTime ranks outside the top two in MAE on
ETTh1, ETTh2, and ETTm1. TimeMosaic leads on both metrics on ETTh2.

\subsection{Ablation Study}
\label{sec:ablation}
We examine the roles of CCTG, NSF, and recursive decomposition.
For the core ablations and drift analysis, we use Solar and ETTm2,
where a 96-step history spans 16 hours and a full day, respectively.
We also test CCTG in CycleNet.
Appendix~\ref{pc} and \ref{app:detailed_ablation} examines the components of CCTG
and NSF, decomposition depth, and residual predictor choice.
Appendices~\ref{sec:forecast_amp_phase_errors} and~\ref{app:transfer_scope}
report forecast amplitude and phase errors and results on additional
backbones, respectively.

\begin{table*}[htbp]
    \centering
    \caption{\textbf{Core ablations.} Means over $P\in\{96,192,336,720\}$. Subscripts use the displayed scores (variant $-$ Full).}
    \label{tab:core_ablation}
    \setlength{\tabcolsep}{5.1pt}
    \renewcommand{\arraystretch}{1.33}
    \resizebox{\linewidth}{!}{%
    \begin{tabular}{@{}lc*{4}{cc}@{}}
    \toprule
    \multirow{2}{*}{Dataset} & \multirow{2}{*}{$P$}
    & \multicolumn{2}{c}{Full NSTime} & \multicolumn{2}{c}{w/o NSF}
    & \multicolumn{2}{c}{w/o CCTG} & \multicolumn{2}{c}{w/o Decomposition} \\
    \cmidrule(lr){3-4}\cmidrule(lr){5-6}\cmidrule(lr){7-8}\cmidrule(lr){9-10}
    & & MSE & MAE & MSE & MAE & MSE & MAE & MSE & MAE \\
    \midrule
    Solar & Avg & \textbf{0.202} & \textbf{0.253} & \abldiff{0.205}{+0.003} & \abldiff{0.256}{+0.003} & \abldiff{0.204}{+0.002} & \abldiff{0.255}{+0.002} & \abldiff{0.212}{+0.010} & \abldiff{0.260}{+0.007} \\
    ETTm2 & Avg & \textbf{0.265} & \textbf{0.312} & \abldiff{0.266}{+0.001} & \abldiff{0.313}{+0.001} & \abldiff{0.268}{+0.003} & \abldiff{0.315}{+0.003} & \abldiff{0.268}{+0.003} & \abldiff{0.314}{+0.002} \\
    \bottomrule
    \end{tabular}}
\end{table*}

\noindent\textbf{Core Ablation.}
Relative to the displayed Full model in Table~\ref{tab:core_ablation},
retaining only the background branch raises MSE by $0.003$ on Solar and
$0.001$ on ETTm2. This comparison removes the entire detail path,
including its residual predictors. The dense-table variant raises MSE
by $0.002$ and $0.003$, respectively. In a separate matched comparison, removing recursive decomposition slightly reduces MSE but increases MAE on Solar, while both metrics remain unchanged to three decimal places on ETTm2. Table~\ref{ablation} in Appendix~\ref{app:detailed_ablation} further examines the contributions of individual components within NSF and CCTG across different forecasting horizons.

% Requires amsmath and booktabs in the manuscript preamble.
% Matched drift comparisons on Solar and ETTm2.

\textbf{Amplitude--Phase Drift.}
\label{sec:directed_drift}
To investigate how the forecasting gains from explicit amplitude
and phase modeling vary with the corresponding drift levels,
we evaluate amplitude and circular phase errors in the final
forecasts (Appendix~\ref{sec:forecast_amp_phase_errors}) and
compare the forecasting performance of Full and each ablation
across different drift levels.

\begin{figure}[t]
	\centering
	\begin{minipage}[t]{0.485\linewidth}
		\centering
		\includegraphics[width=0.98\linewidth]{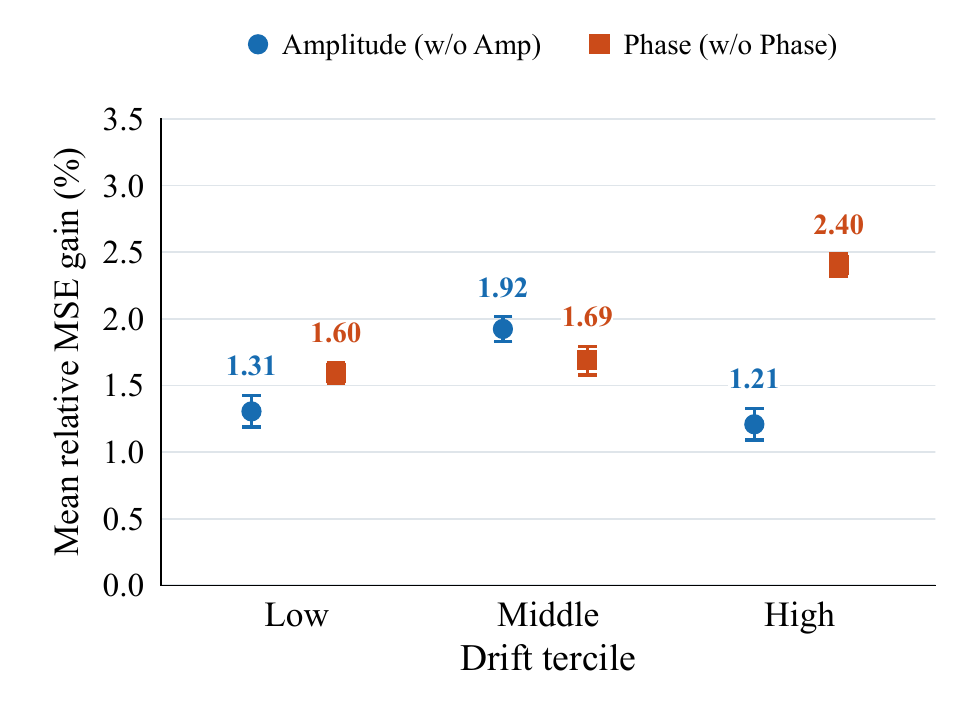}
		\caption{\textbf{Solar drift ablations.} Points show mean relative MSE gains over four horizons with 95\% paired bootstrap intervals.}
		\label{fig:directed_drift_solar}
	\end{minipage}\hfill%
	\begin{minipage}[t]{0.485\linewidth}
		\centering
		\includegraphics[width=0.98\linewidth]{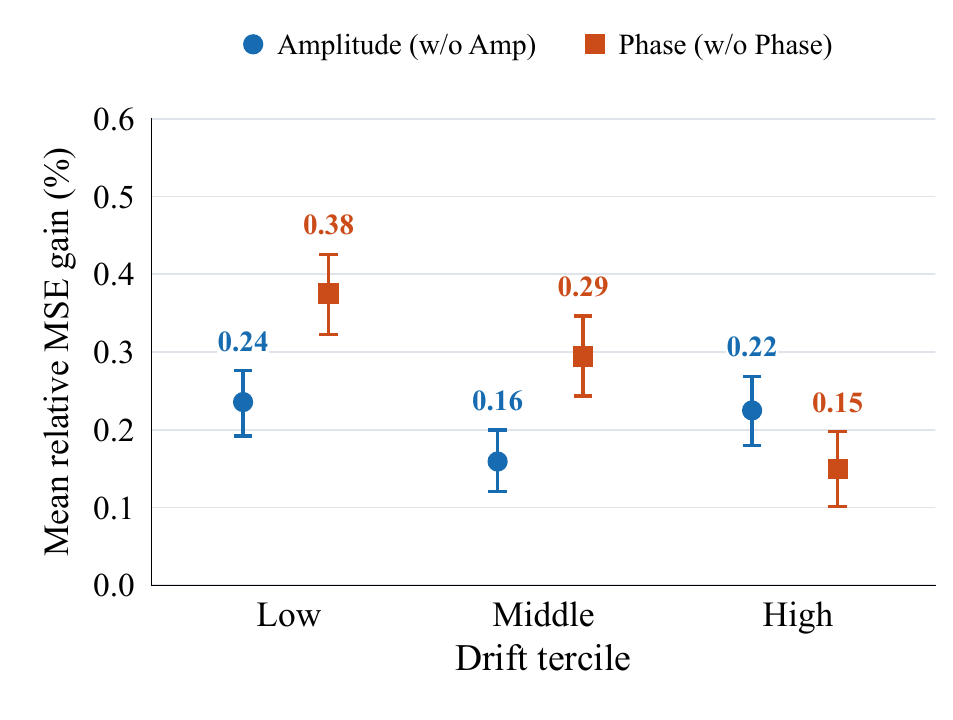}
		\caption{\textbf{ETTm2 drift ablations.} Points show mean relative MSE gains over four horizons with 95\% paired bootstrap intervals.}
		\label{fig:directed_drift}
	\end{minipage}
\end{figure}

For each channel, we project the detrended history and observed future
onto the dominant nonzero frequency of the history using a common time
coordinate. We compute the symmetric relative amplitude change and
circular phase displacement, then aggregate each measure across
channels using spectral reliability weights. For each dataset, forecast horizon, and drift measure,
we divide the test windows into low-, middle-, and
high-drift groups based on their history--future drift scores.
Within each group, we compare Full with the corresponding ablation
on the same windows. For amplitude drift, \textit{w/o Amp} fixes the
amplitude field to one. For phase drift, \textit{w/o Phase} sets phase
modulation to zero. We use all test windows at each horizon.
For each group $\mathcal{S}$ at a given horizon, we compute the relative MSE reduction as:
\begin{equation}
	\mathrm{Gain}(\mathcal{S})
	=
	\frac{
		\mathrm{MSE}_{\mathrm{ablation}}(\mathcal{S})
		- \mathrm{MSE}_{\mathrm{Full}}(\mathcal{S})
	}{
		\mathrm{MSE}_{\mathrm{ablation}}(\mathcal{S})
	}
	\times 100\%.
	\label{eq:drift_gain}
\end{equation}
We compute each gain separately at each horizon and
give the four horizons equal weight in Table~\ref{tab:directed_drift}
and Figs.~\ref{fig:directed_drift_solar} and~\ref{fig:directed_drift}.
We use paired bootstrap resampling of forecast origins,
sharing each draw across all horizons for which forecasts
are available. Given the overlap between test windows,
we report 95\% bootstrap intervals to characterize the
variability of forecasting gains. On~Solar, the mean amplitude gain peaks at middle
drift ($1.92\%$), while the mean phase gain rises from $1.60\%$
to $2.40\%$ (Fig.~\ref{fig:directed_drift_solar}).

\begin{table}[t]
	\centering
	\caption{\textbf{Amplitude and phase drift across four horizons.}
        We average group size ($\bar N$), Full MSE, ablation MSE, and relative gain
        separately over $P\in\{96,192,336,720\}$. Abl.\ denotes \textit{w/o Amp}
        or \textit{w/o Phase}.}
\label{tab:directed_drift}
	\footnotesize
	\setlength{\tabcolsep}{1.5pt}
	\resizebox{\linewidth}{!}{%
	\begin{tabular}{@{}llrrrrc@{\hspace{8pt}}rrrrc@{}}
		\toprule
		& & \multicolumn{5}{c}{\textbf{Solar}}
		& \multicolumn{5}{c}{\textbf{ETTm2}} \\
		\cmidrule(lr){3-7}\cmidrule(l){8-12}
		Drift & Group & $\bar N$ & Full & Abl. & Gain & 95\% CI & $\bar N$ & Full & Abl. & Gain & 95\% CI \\
\midrule
Amplitude & Low & 3,393 & 0.180490 & 0.182772 & $1.31$ & $[1.188, 1.424]$ & 3,729 & 0.244817 & 0.245446 & $0.24$ & $[0.192, 0.276]$ \\
 & Middle & 3,392 & 0.215910 & 0.220159 & $1.92$ & $[1.827, 2.014]$ & 3,728 & 0.262114 & 0.262564 & $0.16$ & $[0.120, 0.200]$ \\
 & High & 3,392 & 0.217061 & 0.220272 & $1.21$ & $[1.090, 1.329]$ & 3,728 & 0.287202 & 0.287873 & $0.22$ & $[0.180, 0.269]$ \\
\addlinespace[2pt]
Phase & Low & 3,393 & 0.193167 & 0.196544 & $1.60$ & $[1.513, 1.675]$ & 3,729 & 0.200813 & 0.201493 & $0.38$ & $[0.323, 0.425]$ \\
 & Middle & 3,392 & 0.214861 & 0.218459 & $1.69$ & $[1.578, 1.793]$ & 3,728 & 0.268854 & 0.269553 & $0.29$ & $[0.244, 0.346]$ \\
 & High & 3,392 & 0.203252 & 0.208287 & $2.40$ & $[2.321, 2.487]$ & 3,728 & 0.325070 & 0.325575 & $0.15$ & $[0.102, 0.197]$ \\
\bottomrule
	\end{tabular}}
\end{table}
On ETTm2, the mean phase gain decreases from $0.38\%$ to $0.15\%$ as drift increases. The mean amplitude gain is smallest at
middle drift ($0.16\%$, Fig.~\ref{fig:directed_drift}). In a separate comparison of explicit AM--PM synthesis with direct
waveform generation (Direct Waveform), Full has lower amplitude and
circular phase MAE at the history-selected frequency for all four
horizons on both datasets (Appendix~\ref{sec:forecast_amp_phase_errors}). These results demonstrate that explicit amplitude and phase
modeling more accurately captures variations in the amplitude
and phase of recurring patterns. Both modulation components
yield positive average forecasting gains across all three
drift levels on both datasets, although the trends in these
gains vary across datasets.

\noindent \textbf{CCTG Module Analysis.}
\label{sec:cctg_analysis}
We replace CycleNet's discrete Residual Cycle Forecasting (RCF) lookup
with CCTG. Within each pair, we keep the backbone, splits, training
protocol, hyperparameters, and cycle-table size fixed. CCTG learns a
fractional offset per channel and interpolates between neighboring
cycle positions, so the comparison evaluates both changes jointly.
We use the RCF scores in Table~\ref{tab:cctg_transfer} as the controls
for this comparison. 
Across the 16 dataset--horizon settings, CCTG reduces MSE in 14 and
ties in two. It reduces MAE in 12, ties in two, and increases it in two
at the displayed precision.

\begin{table}[t]
	\centering
	\caption{\textbf{CCTG module analysis.} Each pair compares RCF with CCTG.
		Bold indicates the lower error, including ties. Table~\ref{tab:cctg_transfer_full}
		in Appendix~\ref{app:transfer_scope} extends the comparison to other backbones.}
	\label{tab:cctg_transfer}%
	\setlength{\tabcolsep}{3.0pt}
	\renewcommand{\arraystretch}{1.05}
	\resizebox{\textwidth}{!}{%
		\begin{tabular}{cccccccccccccccccc}
			\toprule
			Dataset & \multicolumn{4}{c}{ETTh1} & \multicolumn{4}{c}{ETTh2}
			& Dataset & \multicolumn{4}{c}{PEMS03} & \multicolumn{4}{c}{PEMS04} \\
			\cmidrule(lr){2-5}\cmidrule(lr){6-9}\cmidrule(lr){11-14}\cmidrule(lr){15-18}
			Methods & \multicolumn{2}{c}{RCF} & \multicolumn{2}{c}{CCTG}
			& \multicolumn{2}{c}{RCF} & \multicolumn{2}{c}{CCTG}
			& Methods & \multicolumn{2}{c}{RCF} & \multicolumn{2}{c}{CCTG}
			& \multicolumn{2}{c}{RCF} & \multicolumn{2}{c}{CCTG} \\
			\cmidrule(lr){2-3}\cmidrule(lr){4-5}\cmidrule(lr){6-7}\cmidrule(lr){8-9}
			\cmidrule(lr){11-12}\cmidrule(lr){13-14}\cmidrule(lr){15-16}\cmidrule(lr){17-18}
			Metrics & MSE & MAE & MSE & MAE & MSE & MAE & MSE & MAE
			& Metrics & MSE & MAE & MSE & MAE & MSE & MAE & MSE & MAE \\
			\midrule
			96  & 0.383 & \textbf{0.393} & \textbf{0.380} & 0.395 & 0.289 & 0.338 & \textbf{0.288} & \textbf{0.337}
			& 12 & 0.069 & \textbf{0.176} & \textbf{0.068} & \textbf{0.176} & 0.081 & 0.190 & \textbf{0.077} & \textbf{0.184} \\
			192 & 0.432 & \textbf{0.421} & \textbf{0.428} & 0.422 & \textbf{0.374} & \textbf{0.393} & \textbf{0.374} & \textbf{0.393}
			& 24 & 0.094 & 0.207 & \textbf{0.092} & \textbf{0.204} & 0.105 & 0.220 & \textbf{0.099} & \textbf{0.213} \\
			336 & 0.474 & 0.443 & \textbf{0.464} & \textbf{0.439} & 0.436 & 0.441 & \textbf{0.424} & \textbf{0.435}
			& 48 & 0.144 & 0.259 & \textbf{0.141} & \textbf{0.255} & 0.144 & 0.261 & \textbf{0.137} & \textbf{0.255} \\
			720 & 0.472 & 0.466 & \textbf{0.470} & \textbf{0.460} & \textbf{0.457} & 0.462 & \textbf{0.457} & \textbf{0.461}
			& 96 & 0.192 & 0.291 & \textbf{0.190} & \textbf{0.290} & 0.183 & 0.296 & \textbf{0.171} & \textbf{0.287} \\
			Avg & 0.440 & 0.431 & \textbf{0.436} & \textbf{0.429} & 0.389 & 0.409 & \textbf{0.386} & \textbf{0.407}
			& Avg & 0.125 & 0.233 & \textbf{0.123} & \textbf{0.231} & 0.128 & 0.242 & \textbf{0.121} & \textbf{0.235} \\
			\bottomrule
		\end{tabular}%
	}
\end{table}%

\subsection{Relationship to Generic Statistical Non-Stationarity}

The preceding analyses directly probe the proposed mechanism through component
ablations, deformation-based stratification, and controlled replacement of
cyclic indexing. Temporal pattern deformation describes a regime in which
recurring temporal organization is re-expressed through amplitude, phase, or
relative cross-channel timing. We apply the ADF and KPSS tests~\cite{adf,kpss} to each
input window--variable pair and evaluate NSF gains through
inference-time masking on three subsets defined by
$p_{\mathrm{ADF}}>0.05$, $p_{\mathrm{KPSS}}\leq0.05$,
and their intersection (ADF$\cap$KPSS). These tests characterize generic statistical non-stationarity.
Given the difficulty of directly quantifying non-stationarity in
learned representations, we use these input-level test results
only as complementary diagnostics.
Let $\mathrm{MSE}^{(i)}_{\mathrm{base}}$ and
$\mathrm{MSE}^{(i)}_{\mathrm{NSF}}$ denote the masked and full-model MSEs
for pair $i$, each averaged over forecast steps.
Here we average relative reductions over pairs in subset $\mathcal S$,
whereas Eq.~\eqref{eq:drift_gain} uses group-level MSEs.
\begin{equation}
	\mathrm{Gain}_{\mathrm{NSF}}(\mathcal S)
	=\frac{1}{|\mathcal S|}\sum_{i\in\mathcal S}
	\frac{\mathrm{MSE}^{(i)}_{\mathrm{base}}-\mathrm{MSE}^{(i)}_{\mathrm{NSF}}}
	{\mathrm{MSE}^{(i)}_{\mathrm{base}}}\times100\%.
	\label{eq:gain}
\end{equation}

\begin{table}[t]
	\centering
\caption{\textbf{NSF gains under different non-stationarity criteria.}
			D denotes diagnosed pairs and C the remaining valid pairs.
			All results are averaged over $P\in\{96,192,336,720\}$.
			Full results are provided in Appendix
			Table~\ref{tab:nonstationary_appendix}.}
	\label{nonstationary}
	\setlength{\tabcolsep}{3.2pt}
	\renewcommand{\arraystretch}{1.05}
	\resizebox{\textwidth}{!}{%
		\begin{tabular}{cccc@{\hspace{1.0em}}lccc@{\hspace{1.0em}}cccc}
			\toprule
		\multicolumn{4}{c}{$p_{\mathrm{ADF}}>0.05$}
		& \multicolumn{4}{c}{$p_{\mathrm{KPSS}}\leq0.05$}
		& \multicolumn{4}{c}{ADF$\cap$KPSS} \\
			\cmidrule(lr){1-4}\cmidrule(lr){5-8}\cmidrule(lr){9-12}
			Dataset & Diagnosed Ratio & Gain (D) & Gain (C)
			& Dataset & Diagnosed Ratio & Gain (D) & Gain (C)
			& Dataset & Diagnosed Ratio & Gain (D) & Gain (C) \\
			\midrule
			ETTh1 & 17.36\% & 7.26\% & 14.97\% & ETTh1 & 15.10\% & 7.24\% & 14.78\% & ETTh1 & 9.37\% & 6.98\% & 14.32\% \\
ETTh2 & 26.13\% & 7.70\% & 3.63\% & ETTh2 & 29.87\% & 7.51\% & 3.49\% & ETTh2 & 19.24\% & 8.50\% & 3.79\% \\
ETTm1 & 88.03\% & 17.05\% & 7.21\% & ETTm1 & 58.74\% & 17.43\% & 13.65\% & ETTm1 & 54.27\% & 17.97\% & 13.38\% \\
ETTm2 & 64.15\% & 11.10\% & 9.97\% & ETTm2 & 51.48\% & 14.09\% & 7.09\% & ETTm2 & 38.37\% & 14.50\% & 8.32\% \\
Weather & 80.30\% & 6.03\% & 8.83\% & Weather & 72.01\% & 4.59\% & 11.69\% & Weather & 60.62\% & 3.68\% & 11.05\% \\
			\bottomrule
		\end{tabular}%
	}
\end{table}

\noindent\textbf{Results and Discussion.}
As shown in Table~\ref{nonstationary}, NSF achieves positive
average gains on both the diagnosed subsets (D) and their
complements (C) across all five datasets and three diagnostic
criteria, with gains ranging from $3.49\%$ to $17.97\%$.
Across all three criteria, NSF yields larger average gains on D
than on C for ETTh2, ETTm1, and ETTm2, whereas the opposite
holds for ETTh1 and Weather. These results suggest that the
relationship between NSF gains and statistical non-stationarity
is dataset-dependent. Taken together with the preceding amplitude--phase ablations,
our theoretical analysis suggests that temporal pattern
deformation can induce second-order non-stationarity through
amplitude and phase variations. However, accurately characterizing
how non-stationarity in the observed series manifests in the
learned feature space remains challenging. We therefore use
ADF and KPSS only as complementary diagnostics for analyzing
NSF gains.

\noindent\textbf{Variable-Level Relationship.}
To further examine how widespread NSF's forecasting gains are
across variables and how these gains relate to statistical
non-stationarity, we analyze the association between each
variable's ADF and KPSS $p$-values and its mean forecasting gain.
As shown in Fig.~\ref{fig:gain_vs_nonstationarity}, variables
with similar ADF $p$-values can exhibit substantially different
forecasting gains. These results suggest that NSF effectively
improves forecasting accuracy across time series with diverse
statistical properties, while the magnitude of its gains is
difficult to explain solely through conventional stationarity tests.
\section{Conclusion}
We investigate temporal pattern deformation in long-horizon
forecasting, where recurring patterns remain informative despite
changes in amplitude, phase, and cross-channel alignment.
Under a shared random-phase assumption, we establish how such
deformation can induce structured second-order non-stationarity
and contribute to forecasting errors.
Motivated by this analysis, we propose NSTime, which integrates
recursive decomposition, continuous cyclic alignment through
CCTG, and explicit amplitude--phase modeling through NSF.
Further analyses reveal that the benefits of amplitude--phase
modeling vary across datasets and drift levels. Given the
difficulty of directly characterizing non-stationarity in
learned representations, we employ multiple complementary
diagnostic strategies to indirectly assess its relationship
with these forecasting gains.

\subsection*{AI use statement}

We used generative AI tools to assist with experiment management, manuscript preparation, code improvement, and language polishing.

\subsection*{Ethics statement}

This work studies general-purpose time-series forecasting using established public benchmark datasets. It does not involve human subjects, personally identifiable information, or the collection of new sensitive data. The proposed method is intended for general forecasting research. As with other
forecasting systems, predictions may be imperfect and should not be used as the sole basis for safety-critical or high-stakes decisions without appropriate domain-specific validation and human oversight. We follow the ICLR Code of
Ethics and the usage requirements of the datasets and baselines considered in this work.

\subsection*{Reproducibility statement}

We provide detailed information to facilitate reproduction of our results. The model formulation and implementation-relevant specifications are described in Section~3 and Appendix~B. The datasets, forecasting settings, evaluation metrics, training protocol, and additional experimental details are documented
in Section~4 and the corresponding experimental appendices. Complete per-horizon results, few-shot evaluations, extended ablations, analyses of temporal pattern deformation and statistical non-stationarity, sensitivity
studies, and efficiency results are reported in Appendices~C--H. These
materials document the settings used for the reported experiments and provide
the information necessary to reproduce the main empirical findings.

\bibliography{iclr2027_conference}
\bibliographystyle{iclr2027_conference}

\appendix

\section{Additional Details for Modeling Temporal Pattern Deformation}
\label{app:theory}

We first formalize the second-order motivation behind the main-paper
amplitude--phase view, then specify how NSTime realizes that view. The argument
motivates a forecasting prior. 

\subsection{Second-Order Motivation and Exact WSS Criterion}
A real-valued process $\{h(t)\}_{t\in\mathbb{Z}}$ is wide-sense stationary
(WSS) when its mean is constant and its autocovariance depends only on lag.
Consider
\begin{equation}
	h(t)=A(t)\cos\!\big(\omega t+\widetilde\phi(t)+\phi_0\big),
	\label{eq:app_h}
\end{equation}
where $A(t)\geq0$ and $\widetilde\phi(t)$ are deterministic and finite, and
$\phi_0\sim\mathrm{Unif}[0,2\pi)$ is one random phase shared across all $t$. This
global phase gives zero mean while retaining modulation in the covariance. All
expectations below are taken with respect to $\phi_0$. Finiteness of $A(t)$
guarantees finite second moments.

Because $\mathbb{E}_{\phi_0}[\cos(\alpha+\phi_0)]=0$,
$\mathbb{E}[h(t)]=0$. For deterministic $u$ and $v$, the product-to-sum
identity gives:
\begin{equation}
	\mathbb{E}_{\phi_0}
	[\cos(u+\phi_0)\cos(v+\phi_0)]
	=\tfrac12\cos(u-v).
	\label{eq:app_random_phase_identity}
\end{equation}
Substituting the phases at $t$ and $t+\tau$ yields:
\begin{equation}
	\mathrm{Cov}\!\big(h(t),h(t+\tau)\big)
	=\frac{1}{2}A(t)A(t+\tau)
	\cos\!\Big(\omega\tau+\Delta_{\tau}\widetilde\phi(t)\Big),
	\label{eq:app_autocov_general}
\end{equation}
where $\Delta_{\tau}\widetilde\phi(t)=\widetilde\phi(t+\tau)-
\widetilde\phi(t)$. Since $h(t)$ has zero mean, it is wide-sense stationary if and only if
the covariance in Eq.~\ref{eq:app_autocov_general} is independent of
$t$ for every fixed lag $\tau$. If this covariance depends on $t$ at
some fixed lag, the component exhibits the structured second-order
non-stationarity described in Sec.~\ref{sec:formulation}. The case
$\tau=0$ corresponds to the variance.

\subsection{Stationary Special Case and Departures}
\begin{proposition}
	If $A(t)\equiv A$ and $\widetilde\phi(t)=\beta t+\phi_c$ for constants $A\geq0$, $\beta$, and $\phi_c$, then the process in Eq.~\ref{eq:app_h} is WSS.
\end{proposition}
\begin{proof}
	In this case $\Delta_{\tau}\widetilde\phi(t)=\beta\tau$, and hence:
	\[
	\mathrm{Cov}\!\big(h(t),h(t+\tau)\big)
	=\tfrac12 A^2\cos\!\big((\omega+\beta)\tau\big),
	\]
	which depends only on $\tau$.
\end{proof}

At zero lag,
\begin{equation}
	\mathrm{Var}[h(t)]=\tfrac12 A(t)^2.
\end{equation}
Thus, any nonconstant amplitude makes the variance time dependent. With constant
amplitude, non-affine phase generally introduces time dependence through
$\Delta_{\tau}\widetilde\phi(t)$. Special cosine symmetries remain possible, so
Eq.~\ref{eq:app_autocov_general} is the exact criterion. The proposition gives
a sufficient stationary case, not a necessary characterization of all WSS
realizations.

\subsection{Connection to AM--PM Non-Stationary Forecasting}
For a predicted component $\widehat h(t)$ sharing the carrier and
random phase $\phi_0$ of $h(t)$, let $\widehat A(t)$ denote its
amplitude and $\delta(t)$ its phase difference from $h(t)$.
Eq.~\ref{eq:app_random_phase_identity} gives:
\[
\mathbb{E}_{\phi_0}[\widehat h(t)h(t)]
= \tfrac12 \widehat A(t)A(t)\cos\delta(t).
\]
Expanding $\mathbb{E}_{\phi_0}[(\widehat h(t)-h(t))^2]$ and
substituting this cross moment and the two second moments,
$\widehat A(t)^2/2$ and $A(t)^2/2$, yields the squared-error
identity in Section~\ref{sec:formulation}.

At decomposition level $j$, NSF constructs:
\begin{equation}
	\begin{aligned}
		\relax[\mathbf{H}_j(\mathbf{s},T)]_{b,\tau,c}
		&= [\mathbf{A}_j(\mathbf{s},T)]_{b,\tau,c}\\
		&\quad\cdot\cos\!\Big(\omega_j(s_b+\tau)
		+[\boldsymbol\phi_j(\mathbf{s},T)]_{b,\tau,c}\Big).
	\end{aligned}
\end{equation}
CCTG parameterizes amplitude and phase on shared continuous cyclic coordinates.
Under the random-phase construction above, constant amplitude and affine phase
displacement give the WSS special case. Varying fields instead produce
time-varying modulation. NSF itself is not a stochastic process model. It
evaluates deterministic learned fields at the cyclic coordinates associated
with each forecast origin, while the WSS
construction provides a second-order motivation for the representation.
Channel-specific phase differences describe cross-channel temporal alignment,
and residual predictors handle variation outside this structured path.

\subsection{Complete NSTime Specification}
Given a multivariate series $\{\mathbf{x}_{\ell}\}_{\ell=1}^{N}$ and forecast
origin $t$, a training pair is
\begin{equation}
	\mathbf{X}_t=\mathbf{x}_{t-S+1:t}\in\mathbb{R}^{S\times C},\qquad
	\mathbf{Y}_t=\mathbf{x}_{t+1:t+P}\in\mathbb{R}^{P\times C}.
	\label{eq:app_segments}
\end{equation}
NSTime models the structured recurrent component and assigns the remaining
variation to residual predictors. For a batch element $b$, $s_b$ denotes the
cyclic coordinate of its first input point. The first forecast point is queried
at $(s_b+S)\bmod L$. Thus the $T$ used for a generic queried interval in the
main paper equals $S$ for the historical window and $P$ for the forecast window.

\noindent\textbf{Recursive Decomposition.}
Starting from $\mathbf{T}_0=\mathbf{X}_t$, the hierarchical decomposition is:
\begin{equation}
	\begin{aligned}
		\mathbf{T}_j&=\mathrm{MA}_k(\mathbf{T}_{j-1}),
		&\mathbf{D}_j&=\mathbf{T}_{j-1}-\mathbf{T}_j,\\
		\mathbf{B}&=\mathbf{T}_J,
		&j&=1,\ldots,J.
	\end{aligned}
\end{equation}
This construction gives the exact identity
$\mathbf{X}_t=\mathbf{B}+\sum_{j=1}^{J}\mathbf{D}_j$.

\noindent\textbf{Continuous Circular Temporal Generators.}
Each CCTG maintains a circular table $\mathbf{M}\in\mathbb{R}^{L\times C}$.
The full parameterization uses the low-rank form
\begin{equation}
	\mathbf{M}=\mathbf{U}\mathbf{V},\qquad
	\mathbf{U}\in\mathbb{R}^{L\times r},\quad
	\mathbf{V}\in\mathbb{R}^{r\times C},
	\label{eq:app_lowrank}
\end{equation}
and circular smoothing $\widetilde{\mathbf{M}}=
\mathcal{S}_{\mathrm{circ}}(\mathbf{M})$. For a normalized kernel
$\{w_{\ell}\}_{\ell=-h}^{h}$, the operator has the form
\begin{equation}
	\begin{aligned}
		\relax[\mathcal{S}_{\mathrm{circ}}(\mathbf{M})]_{k,c}
		&=\sum_{\ell=-h}^{h}w_{\ell}
		\mathbf{M}_{(k+\ell)\bmod L,c},\\
		&\hspace{18mm}\sum_{\ell=-h}^{h}w_{\ell}=1.
	\end{aligned}
	\label{eq:app_circular_smoothing}
\end{equation}
The corresponding ablations replace this factorization with a full table or
replace circular smoothing with the identity operator.

For field $q\in\{A,\phi\}$ at decomposition level $j$, batch element $b$, step
$\tau\in\{0,\ldots,T-1\}$, and channel $c$, let
$u_{b,\tau,c}^{(q)}=s_b+\tau+\delta_{j,c}^{(q)}$,
$k_0=\lfloor u_{b,\tau,c}^{(q)}\rfloor$, $k_1=k_0+1$, and
$\alpha=u_{b,\tau,c}^{(q)}-k_0$. Circular interpolation gives
\begin{equation}
	G(\mathbf{s},T)_{b,\tau,c}=(1-\alpha)
	\widetilde{\mathbf{M}}_{k_0\bmod L,c}
	+\alpha\widetilde{\mathbf{M}}_{k_1\bmod L,c}.
	\label{eq:app_interp}
\end{equation}
Amplitude and phase use independent tables and offsets. The background CCTG
has its own table and offsets. Factorization, smoothing, and interpolation
change parameterization and access geometry, not the number $L$ of cycle
positions. At integer coordinates, interpolation reduces exactly to discrete
circular lookup.

\noindent\textbf{Periodicity and Representation Scope.}
Modulo indexing makes every generated field periodic in its start coordinate,
so $G_j^{(q)}(s+L,T)=G_j^{(q)}(s,T)$. The compatible carrier satisfies
$\omega_jL=2\pi m_j$. Therefore,
\begin{equation}
	\mathbf{H}_j(s+L,T)=\mathbf{H}_j(s,T).
	\label{eq:app_periodic_scope}
\end{equation}
The structured path consequently represents an $L$-periodic modulation field.
Under the random-phase construction, a nonconstant periodic amplitude or phase
displacement is generally cyclostationary rather than WSS because its
second-order statistics depend periodically on $t$.  Background and residual branches are
responsible for departures from this bounded cyclic prior.

\noindent\textbf{Background and Residual Forecasting.}
For the background branch,
\begin{equation}
	\mathbf{C}^{\mathrm{in}}_B=G^{(B)}(\mathbf{s},S),\qquad
	\mathbf{C}^{\mathrm{out}}_B=G^{(B)}((\mathbf{s}+S)\bmod L,P),
	\label{eq:app_base_cycles}
\end{equation}
and
\begin{equation}
	\widehat{\mathbf{B}}=
	F_B\!\left((\mathbf{B}-\mathbf{C}^{\mathrm{in}}_B)^\top\right)^\top
	+\mathbf{C}^{\mathrm{out}}_B,
	\label{eq:app_base_pred}
\end{equation}
where $F_B:\mathbb{R}^{C\times S}\rightarrow\mathbb{R}^{C\times P}$.

\noindent\textbf{AM--PM Non-Stationary Modeling.}
At decomposition level $j$, CCTGs produce:
\begin{equation}
	\begin{aligned}
		\mathbf{A}_j(\mathbf{s},T)
		&=\operatorname{Softplus}\!\left(G_j^{(A)}(\mathbf{s},T)\right),\\
		\boldsymbol\phi_j(\mathbf{s},T)
		&=G_j^{(\phi)}(\mathbf{s},T).
	\end{aligned}
	\label{eq:app_amp_phase}
\end{equation}
The total phase and AM--PM component are:
\begin{equation}
	\begin{aligned}
		\bigl[\boldsymbol{\Phi}_j(\mathbf{s},T)\bigr]_{b,\tau,c}
		&=\omega_j(s_b+\tau)
		+[\boldsymbol\phi_j(\mathbf{s},T)]_{b,\tau,c},\\
		\mathbf{H}_j(\mathbf{s},T)
		&=\mathbf{A}_j(\mathbf{s},T)\odot
		\cos\!\big(\boldsymbol\Phi_j(\mathbf{s},T)\big),\\
		\omega_j&=\frac{2\pi m_j}{L},\qquad m_j\in\mathbb{N}.
	\end{aligned}
	\label{eq:app_ampm_full}
\end{equation}
History and forecast query consecutive intervals of the same cyclic field:
\begin{equation}
	\mathbf{H}^{\mathrm{in}}_j=\mathbf{H}_j(\mathbf{s},S),\qquad
	\mathbf{H}^{\mathrm{out}}_j=
	\mathbf{H}_j((\mathbf{s}+S)\bmod L,P).
\end{equation}
A channel-wise gate and a bounded signed residual coefficient give:
\begin{equation}
	\begin{aligned}
		\boldsymbol{\lambda}_j&=\sigma(\mathbf{g}_j),\qquad
		\mathbf{R}_j=\mathbf{D}_j-\boldsymbol{\lambda}_j\odot
		\mathbf{H}^{\mathrm{in}}_j,\\
		\widehat{\mathbf{D}}_j&=\boldsymbol{\lambda}_j\odot
		\mathbf{H}^{\mathrm{out}}_j+\tanh(a_j)
		F_{R,j}(\mathbf{R}_j^\top)^\top,
	\end{aligned}
	\label{eq:app_detail_pred}
\end{equation}
where $\boldsymbol{\lambda}_j\in(0,1)^C$ is broadcast over time,
$a_j\in\mathbb{R}$, $\rho_j\equiv\tanh(a_j)$ is the learned residual scale
used in the main paper, and
$F_{R,j}:\mathbb{R}^{C\times S}\rightarrow\mathbb{R}^{C\times P}$.
The final forecast is
\begin{equation}
	\widehat{\mathbf{Y}}=\widehat{\mathbf{B}}+
	\sum_{j=1}^{J}\widehat{\mathbf{D}}_j.
	\label{eq:app_final}
\end{equation}
CCTG supplies aligned cyclic coordinates, NSF models amplitude and phase
variation for each detail residual, and the residual branches capture dynamics
not explained by this prior. All branches are optimized jointly with the MSE
objective in the main paper.

% \noindent\textbf{Identifiability and scope.}
%Amplitude and phase are forecasting variables, not uniquely identifiable physical quantities. Phase is periodic, amplitude--phase trade-offs can admit equivalent reconstructions, and the residual path can absorb structure outside the cyclic prior. NSTime constrains, but does not remove, this ambiguity through the recursive decomposition, shared cyclic coordinates, smooth low-rank fields, and channel-wise gates. The experiments evaluate a predictive claim and use matched interventions to assess the contribution of the structured path under the reported protocols. They do not establish causal or physically unique component recovery.

\section{Experimental Protocol and Full Benchmark Results}
\label{app:protocol_results}
This section supplies the protocol and disaggregated evidence behind the
main-paper averages. 

\subsection{Datasets and Forecasting Protocol}
\label{sec:datasets}
Our main comparison covers 11 multivariate benchmarks spanning energy, weather, and traffic at multiple temporal resolutions. We use $S=96$ and
$P\in\{96,192,336,720\}$, except PEMS, which uses
$P\in\{12,24,48,96\}$. Data splits follow the main paper, and $J=3$ unless
stated otherwise. The model predicts all channels jointly from the same input
window. Reported MSE and MAE aggregate over forecast steps and channels.

\noindent\textbf{ETT datasets.}
The Electricity Transformer Temperature datasets contain seven load and temperature variables. We use ETTh1 and ETTh2 at hourly resolution and ETTm1 and ETTm2 at 15-minute resolution.

\noindent\textbf{Weather dataset.}
Weather contains 21 meteorological variables, including temperature, humidity, wind, and pressure, sampled every 10 minutes.

\noindent\textbf{Electricity dataset.}
Electricity records hourly consumption for 321 clients.

\noindent\textbf{Traffic dataset.}
Traffic records hourly road occupancy rates measured by 862 sensors on San Francisco Bay Area freeways.

\noindent\textbf{Solar dataset.}
Solar records generation from 137 photovoltaic plants at 10-minute resolution.

\noindent\textbf{PEMS datasets.}
PEMS03, PEMS04, PEMS07, and PEMS08 record traffic flow from road sensors at 5-minute resolution. Their channel counts range from 170 to 883.

\noindent\textbf{Dataset statistics.}
Table~\ref{tab:dataset_stats} summarizes length, dimensionality, and sampling
resolution.

\subsection{Baselines} \label{base}
We compare NSTime with Koopa~\cite{koopa}, TimeBridge~\cite{timebridge},
DTAF~\cite{tnon}, TimeMosaic~\cite{timemosaic}, RAFT~\cite{raft},
S-Mamba~\cite{smamba}, CycleNet~\cite{cyclenet},
iTransformer~\cite{transformer}, DLinear~\cite{are} 
Crossformer~\cite{crossformer}, Time-VLM~\cite{timevlm}, Time-LLM~\cite{timellm} GPT4TS~\cite{oft}, TimesNet~\cite{timesnet}, FEDFormer~\cite{fedformer}, Autoformer~\cite{autoformer}, Stationary~\cite{liu2022non}, ETSFormer~\cite{etsformer}, LightTS~\cite{lightts}, Informer~\cite{informer}, Reformer~\cite{reformer}, FilterNet~\cite{filternet}. These methods provide representative
comparisons across complementary forecasting paradigms, including latent
dynamics, non-stationary and frequency-aware modeling, recurrent temporal
patterns, state-space models, linear forecasting, and Transformer
architectures. They also span different assumptions about temporal structure,
cross-variable dependence, and model complexity. All baselines are reported over the same datasets and prediction horizons,
enabling a consistent comparison across methods and forecasting settings.

\begin{table}[!htbp]
	\centering
	\caption{Dataset statistics.}
	\label{tab:dataset_stats}
	\setlength{\tabcolsep}{3pt}
	\scalebox{0.90}{%
		\begin{tabular}{lccc}
			\toprule
			Dataset & Time Steps ($T$) & Variables ($C$) & Resolution \\
			\midrule
			ETTh1  & 17{,}420 & 7   & 1 hour \\
			ETTh2  & 17{,}420 & 7   & 1 hour \\
			ETTm1  & 69{,}680 & 7   & 15 minutes \\
			ETTm2  & 69{,}680 & 7   & 15 minutes \\
			\midrule
			Weather & 52{,}696 & 21  & 10 minutes \\
			Electricity & 26{,}304 & 321 & 1 hour \\
			Solar & 52{,}560 & 137 & 10 minutes \\
			\midrule
			PEMS03 & 26{,}208 & 358 & 5 minutes \\
			PEMS04 & 16{,}992 & 307 & 5 minutes \\
			PEMS07 & 28{,}224 & 883 & 5 minutes \\
			PEMS08 & 17{,}856 & 170 & 5 minutes \\
			\bottomrule
	\end{tabular}}
\end{table}
\subsection{Evaluation Metrics}
\label{app:metrics}

We report MSE and MAE for forecasting. ADF, KPSS, and the amplitude--phase
drift statistics are post-hoc diagnostics.

\subsubsection{Forecasting Accuracy Metrics}

For target $\mathbf{Y}$ and prediction $\widehat{\mathbf{Y}}$ in
$\mathbb{R}^{P\times C}$, both metrics average over horizons and channels.

\noindent\textbf{Mean Squared Error (MSE).}
\begin{equation}
	\mathrm{MSE}
	=
	\frac{1}{PC}
	\sum_{\tau=1}^{P}\sum_{c=1}^{C}
	\left( Y_{\tau,c} - \widehat{Y}_{\tau,c} \right)^2.
\end{equation}

\noindent\textbf{Mean Absolute Error (MAE).}
\begin{equation}
	\mathrm{MAE}
	=
	\frac{1}{PC}
	\sum_{\tau=1}^{P}\sum_{c=1}^{C}
	\left| Y_{\tau,c} - \widehat{Y}_{\tau,c} \right|.
\end{equation}

\subsubsection{Non-Stationarity Diagnostics}
\label{kpss}
For each input-window--variable pair, ADF$>0.05$ indicates insufficient
evidence to reject a unit root, while KPSS$\leq0.05$ rejects stationarity. Their
intersection requires both criteria. These tests diagnose generic statistical
non-stationarity rather than temporal pattern deformation, so they are used as
descriptive indicators rather than ground-truth labels.

\noindent\textbf{Augmented Dickey--Fuller (ADF) Test.}
The ADF regression is
\begin{equation}
	\Delta x_t = \alpha + \beta t + \gamma x_{t-1} + \sum_{i=1}^{p} \delta_i \Delta x_{t-i} + \varepsilon_t,
\end{equation}
where $\Delta x_t = x_t - x_{t-1}$.
The unit-root null is $\gamma=0$. More negative test statistics provide stronger evidence against this null.

\noindent\textbf{Kwiatkowski--Phillips--Schmidt--Shin (KPSS) Test.}
KPSS decomposes the series as:
\begin{equation}
	x_t = d_t + r_t + \varepsilon_t, \qquad
	r_t = r_{t-1} + u_t,
\end{equation}
where $d_t$ is a constant or deterministic linear trend, $\varepsilon_t$ is stationary, and $u_t$ is a random-walk innovation. Under the stationarity null, $\operatorname{Var}(u_t)=0$.

Let $\{\hat{\varepsilon}_t\}$ be the residuals after fitting $d_t$, and define
\begin{equation}
	S_t = \sum_{i=1}^{t} \hat{\varepsilon}_i .
\end{equation}
The KPSS statistic is then computed as:
\begin{equation}
	\mathrm{KPSS}
	=
	\frac{1}{T^2 \hat{\sigma}^2}
	\sum_{t=1}^{T} S_t^2,
\end{equation}
where $\hat{\sigma}^2$ estimates the long-run variance of $\varepsilon_t$. Larger values provide stronger evidence against the stationarity null.

\subsection{Parameter Configuration.}
\label{pc}
\textbf{Cycle-Length Selection.}
We select a reference period $T_{\mathrm{ref}}$ based on the expected calendar recurrence of each dataset. Given the sampling interval $\Delta t$, we express this period in sampling steps as:
\begin{equation}
L=\frac{T_{\mathrm{ref}}}{\Delta t}.
\end{equation}
We use a 24-hour reference period for ETT, Weather, Solar, and PEMS
to align the same time of day across days. Specifically, we use $L=24$ for the hourly ETTh1 and ETTh2 datasets and $L=96$ for the 15-minute ETTm1 and ETTm2 datasets. We use $L=144$ for the 10-minute Weather and Solar datasets and $L=288$ for the 5-minute PEMS03, PEMS04, PEMS07, and PEMS08 datasets. For the hourly Electricity dataset, we use a seven-day reference period, giving $L=168$. This allows the same hour on a weekday and a weekend to occupy different cycle positions.

The value of $L$ is specified in the dataset configuration before
model fitting. It sets both the number of positions in each cycle
table and the recurrence interval of the circular coordinate.
In particular, positions separated by $L$ steps are equivalent under modulo-$L$ indexing. For a given dataset, the background, amplitude, and phase generators share this cycle length. The history length $S$ and forecast length $P$ determine the intervals queried on the resulting coordinate system.

\textbf{Carrier Harmonics.} For detail branch $j$, we set the harmonic order to $m_j=2^{j-1}$, starting with the fundamental at $j=1$. Given a reference cycle of length $L$, the carrier has angular frequency $\omega_j=2\pi m_j/L$ and period $L/m_j$. Each successive branch doubles the carrier frequency and halves the carrier period, yielding equal spacing on a logarithmic frequency scale. Advancing the coordinate by $L$ adds $2\pi m_j$ to the carrier phase. Since $m_j$ is an integer and the learned amplitude and phase fields also repeat every $L$ steps, $L$ is a common period of the modulated components.

\textbf{Smoothing and Factorization.}
We use three recursive decomposition levels, one for each detail branch.
Let $\mathcal{S}_3$ denote a centered moving average with a window of
width three. This is the smallest nontrivial odd-width window, using one
neighbor on each side of an interior position. Repeated applications of
$\mathcal{S}_3$ produce successively smoothed backgrounds, and each
detail residual is the difference between two successive backgrounds:
\begin{equation}
\mathbf{D}_j
=
(I-\mathcal{S}_3)\mathcal{S}_3^{j-1}\mathbf{X},
\qquad j=1,2,3.
\end{equation}
The differences telescope, yielding the exact reconstruction:
\begin{equation}
\mathbf{X}
=
\mathcal{S}_3^3\mathbf{X}
+
\sum_{j=1}^{3}\mathbf{D}_j.
\end{equation}

Circular smoothing is applied separately to the learned cycle tables. In the reference configuration, we apply a width-five circular moving average twice to the background cycle table. Each pass averages a position with its two neighbors on either side, wrapping at the cycle boundary. The two passes are equivalent to a circular convolution with the triangular kernel.
\begin{equation}
\mathbf{w}_{\mathrm{eff}}
=
\frac{1}{25}(1,2,3,4,5,4,3,2,1).
\end{equation}
This kernel gives greater weight to nearby positions. The two passes
also square the single-pass gain of each cyclic Fourier mode, further
attenuating modes already suppressed by one pass. We omit circular
smoothing for the amplitude and phase tables to preserve their ability
to vary sharply between adjacent cycle positions.

Each cycle table is independently factorized as:
\begin{equation}
\mathbf{M}=\mathbf{U}\mathbf{V},
\qquad
\mathbf{U}\in\mathbb{R}^{L\times r},
\qquad
\mathbf{V}\in\mathbb{R}^{r\times C}.
\end{equation}
Within each table, the columns of $\mathbf{U}$ define $r$ shared
temporal basis profiles, and each column of $\mathbf{V}$ specifies
the coefficients for one channel. The reference configuration uses
a common factor width of $r=64$ for the background, amplitude, and
phase tables. The resulting rank satisfies
$\operatorname{rank}(\mathbf{M})\leq\min\{L,C,64\}$. The factorization
therefore imposes a strict rank constraint when $64<\min\{L,C\}$.

\noindent\textbf{Background Forecasting Head.}
The background head $F_B$ maps
$(\mathbf{B}-\mathbf{C}_B^{\mathrm{in}})^\top\in\mathbb{R}^{C\times S}$
to $P$ future deviations from the cyclic template per channel.
All three heads share temporal weights across channels.
The shallow and deep heads are MLPs with one and two hidden layers,
respectively. The mixer head extends the shallow MLP with a residual
projection across channels. For the first hidden representation
$\mathbf{H}_B\in\mathbb{R}^{C\times d_B}$, it computes
\[
\widetilde{\mathbf{H}}_B
= \mathbf{H}_B + \frac{1}{\sqrt{C}}\mathbf{W}_{\mathrm{mix}}\mathbf{H}_B,
\qquad \mathbf{W}_{\mathrm{mix}}\in\mathbb{R}^{C\times C}
\]
before applying ReLU. We initialize the learnable matrix
$\mathbf{W}_{\mathrm{mix}}$ to zero.
The deep and mixer heads apply dropout after the last hidden activation
and before the output projection. We provide the background head configuration for each dataset
and forecast horizon in our public code repository.

\subsection{Full Per-Horizon Forecasting Results}
\label{fullcomparative}
Table~\ref{all_results} compares the forecasting performance of all models at each prediction horizon.
\begin{table*}[!htbp]
	\centering
	\caption{Per-horizon forecasting results. Bold and underlined entries mark
		the best and second-best values. Ties are retained.}
	\label{all_results}
	\scalebox{0.47}{
		\begin{tabular}{c|c|cc|cc|cc|cc|cc|cc|cc|cc|cc|cc|cc}
			\toprule
			\multirow{2}{*}{Dataset} & \multirow{2}{*}{$P$} & \multicolumn{2}{c|}{NSTime} & \multicolumn{2}{c|}{DTAF} & \multicolumn{2}{c|}{TimeMosaic} & \multicolumn{2}{c|}{TimeBridge} & \multicolumn{2}{c|}{RAFT} & \multicolumn{2}{c|}{S-Mamba} & \multicolumn{2}{c|}{CycleNet} & \multicolumn{2}{c|}{iTransformer} & \multicolumn{2}{c|}{Koopa} & \multicolumn{2}{c|}{DLinear} & \multicolumn{2}{c}{Crossformer} \\
			& & MSE & MAE & MSE & MAE & MSE & MAE & MSE & MAE & MSE & MAE & MSE & MAE & MSE & MAE & MSE & MAE & MSE & MAE & MSE & MAE & MSE & MAE \\
			\midrule
			\multirow{4}{*}{ETTh1} & 96 & \textbf{0.363} & \underline{0.388} & 0.376 & \textbf{0.385} & \underline{0.369} & 0.389 & 0.375 & 0.390 & 0.376 & 0.401 & 0.386 & 0.405 & 0.388 & 0.398 & 0.386 & 0.405 & 0.385 & 0.408 & 0.381 & 0.393 & 0.423 & 0.448 \\
			& 192 & \textbf{0.406} & 0.416 & 0.427 & \textbf{0.414} & \underline{0.416} & \underline{0.415} & 0.428 & 0.421 & 0.417 & 0.424 & 0.443 & 0.437 & 0.438 & 0.459 & 0.441 & 0.436 & 0.445 & 0.434 & 0.431 & 0.434 & 0.471 & 0.474 \\
			& 336 & \textbf{0.450} & \underline{0.438} & 0.461 & \textbf{0.435} & \underline{0.454} & \textbf{0.435} & 0.470 & 0.443 & \underline{0.454} & 0.441 & 0.489 & 0.468 & 0.476 & 0.456 & 0.487 & 0.458 & 0.489 & 0.460 & 0.475 & 0.450 & 0.570 & 0.546 \\
			& 720 & \textbf{0.456} & 0.462 & \underline{0.458} & \textbf{0.453} & 0.461 & \underline{0.458} & 0.481 & 0.481 & 0.465 & 0.465 & 0.502 & 0.489 & 0.478 & 0.470 & 0.503 & 0.491 & 0.497 & 0.480 & 0.497 & 0.494 & 0.653 & 0.621 \\
			\midrule
			\multirow{4}{*}{ETTh2} & 96 & \textbf{0.281} & 0.337 & 0.287 & \textbf{0.332} & \underline{0.286} & \textbf{0.332} & \underline{0.286} & \underline{0.333} & 0.289 & 0.342 & 0.296 & 0.348 & 0.290 & 0.339 & 0.297 & 0.349 & 0.301 & 0.350 & 0.317 & 0.374 & 0.745 & 0.584 \\
			& 192 & \textbf{0.359} & 0.389 & 0.369 & \underline{0.383} & \underline{0.362} & \textbf{0.380} & 0.364 & 0.385 & 0.382 & 0.400 & 0.376 & 0.396 & 0.376 & 0.394 & 0.380 & 0.400 & 0.375 & 0.398 & 0.412 & 0.438 & 0.877 & 0.656 \\
			& 336 & 0.418 & 0.430 & \underline{0.411} & \underline{0.419} & \textbf{0.409} & \textbf{0.416} & 0.416 & 0.425 & 0.424 & 0.439 & 0.424 & 0.431 & 0.424 & 0.436 & 0.428 & 0.432 & 0.417 & 0.431 & 0.550 & 0.514 & 1.043 & 0.731 \\
			& 720 & \underline{0.425} & 0.442 & 0.428 & \underline{0.438} & \textbf{0.396} & \textbf{0.422} & 0.435 & 0.448 & 0.433 & 0.457 & 0.426 & 0.444 & 0.455 & 0.460 & 0.427 & 0.445 & 0.464 & 0.467 & 0.813 & 0.648 & 1.104 & 0.763 \\
			\midrule
			\multirow{4}{*}{ETTm1} & 96 & \textbf{0.303} & 0.352 & 0.314 & \underline{0.342} & \underline{0.308} & \textbf{0.338} & 0.312 & 0.344 & 0.325 & 0.369 & 0.333 & 0.368 & 0.319 & 0.360 & 0.334 & 0.368 & 0.333 & 0.370 & 0.345 & 0.372 & 0.404 & 0.426 \\
			& 192 & \textbf{0.344} & 0.377 & 0.361 & \textbf{0.367} & 0.364 & \underline{0.368} & 0.366 & 0.377 & 0.364 & 0.388 & 0.376 & 0.390 & \underline{0.360} & 0.381 & 0.377 & 0.391 & 0.374 & 0.391 & 0.380 & 0.389 & 0.450 & 0.451 \\
			& 336 & \textbf{0.379} & \underline{0.402} & 0.395 & \textbf{0.390} & 0.394 & \textbf{0.390} & 0.403 & 0.404 & 0.391 & 0.407 & 0.408 & 0.413 & \underline{0.389} & 0.403 & 0.426 & 0.420 & 0.403 & 0.410 & 0.413 & 0.413 & 0.532 & 0.515 \\
			& 720 & \textbf{0.436} & 0.438 & 0.470 & \underline{0.431} & 0.460 & \textbf{0.428} & 0.454 & 0.438 & \underline{0.444} & 0.438 & 0.475 & 0.448 & 0.447 & 0.441 & 0.491 & 0.459 & 0.467 & 0.447 & 0.474 & 0.453 & 0.666 & 0.589 \\
			\midrule
			\multirow{4}{*}{ETTm2} & 96 & \textbf{0.163} & \textbf{0.245} & 0.175 & 0.252 & \underline{0.170} & \underline{0.248} & 0.173 & 0.250 & 0.176 & 0.264 & 0.179 & 0.263 & 0.172 & 0.267 & 0.180 & 0.264 & 0.181 & 0.263 & 0.193 & 0.292 & 0.287 & 0.366 \\
			& 192 & \textbf{0.226} & \textbf{0.288} & 0.241 & 0.297 & 0.236 & 0.291 & 0.243 & 0.297 & 0.241 & 0.306 & 0.250 & 0.309 & \underline{0.229} & \underline{0.290} & 0.250 & 0.309 & 0.241 & 0.303 & 0.284 & 0.362 & 0.414 & 0.492 \\
			& 336 & \underline{0.286} & \textbf{0.326} & 0.301 & 0.335 & 0.295 & 0.331 & 0.302 & 0.336 & 0.302 & 0.345 & 0.312 & 0.349 & \textbf{0.284} & \underline{0.327} & 0.311 & 0.348 & 0.301 & 0.339 & 0.369 & 0.427 & 0.597 & 0.542 \\
			& 720 & \textbf{0.385} & \underline{0.387} & 0.400 & 0.394 & 0.392 & \textbf{0.386} & 0.399 & 0.394 & 0.404 & 0.405 & 0.411 & 0.406 & \underline{0.389} & 0.391 & 0.412 & 0.407 & 0.404 & 0.403 & 0.554 & 0.522 & 1.730 & 1.042 \\
			\midrule
			\multirow{4}{*}{Electricity} & 96 & \textbf{0.135} & \textbf{0.230} & 0.156 & 0.254 & 0.160 & 0.258 & \underline{0.138} & \underline{0.231} & 0.152 & 0.257 & 0.139 & 0.235 & 0.143 & 0.240 & 0.148 & 0.240 & 0.153 & 0.253 & 0.197 & 0.282 & 0.219 & 0.314 \\
			& 192 & \textbf{0.152} & \underline{0.245} & 0.185 & 0.262 & 0.174 & 0.269 & 0.158 & 0.250 & \underline{0.156} & 0.257 & 0.159 & 0.255 & \textbf{0.152} & \textbf{0.244} & 0.162 & 0.253 & 0.183 & 0.277 & 0.196 & 0.285 & 0.231 & 0.322 \\
			& 336 & \textbf{0.169} & \underline{0.265} & 0.196 & 0.282 & 0.189 & 0.283 & 0.180 & 0.271 & 0.171 & 0.272 & 0.176 & 0.272 & \underline{0.170} & \textbf{0.264} & 0.178 & 0.269 & 0.195 & 0.290 & 0.209 & 0.301 & 0.246 & 0.337 \\
			& 720 & \underline{0.210} & 0.301 & 0.244 & 0.314 & 0.225 & 0.304 & 0.223 & 0.308 & 0.221 & 0.300 & \textbf{0.204} & \textbf{0.298} & 0.212 & \underline{0.299} & 0.225 & 0.317 & 0.230 & 0.317 & 0.245 & 0.333 & 0.280 & 0.363 \\
			\midrule
			\multirow{4}{*}{Solar} & 96 & \textbf{0.177} & 0.246 & 0.232 & 0.255 & 0.209 & 0.248 & 0.196 & \textbf{0.214} & 0.278 & 0.278 & 0.205 & 0.244 & \underline{0.190} & 0.247 & 0.203 & \underline{0.237} & 0.219 & 0.265 & 0.290 & 0.378 & 0.310 & 0.331 \\
			& 192 & \textbf{0.200} & \underline{0.255} & 0.251 & 0.266 & 0.238 & 0.272 & 0.230 & \textbf{0.239} & 0.297 & 0.297 & 0.237 & 0.270 & \underline{0.210} & 0.266 & 0.233 & 0.261 & 0.248 & 0.282 & 0.320 & 0.398 & 0.734 & 0.725 \\
			& 336 & \textbf{0.205} & \textbf{0.252} & 0.312 & 0.295 & 0.255 & 0.277 & 0.250 & \underline{0.258} & 0.311 & 0.311 & 0.258 & 0.288 & \underline{0.217} & 0.266 & 0.248 & 0.273 & 0.272 & 0.296 & 0.353 & 0.415 & 0.750 & 0.735 \\
			& 720 & \underline{0.226} & \textbf{0.260} & 0.291 & 0.291 & 0.257 & 0.284 & 0.256 & \underline{0.264} & 0.318 & 0.325 & 0.260 & 0.288 & \textbf{0.223} & 0.266 & 0.249 & 0.275 & 0.281 & 0.303 & 0.356 & 0.413 & 0.769 & 0.765 \\
			\midrule
			\multirow{4}{*}{Weather} & 96 & \textbf{0.156} & \underline{0.202} & 0.177 & 0.210 & 0.165 & \textbf{0.198} & 0.169 & 0.206 & 0.185 & 0.241 & 0.165 & 0.210 & \underline{0.158} & 0.203 & 0.174 & 0.214 & \underline{0.158} & 0.204 & 0.196 & 0.255 & \underline{0.158} & 0.230 \\
			& 192 & \textbf{0.204} & \underline{0.246} & 0.220 & 0.250 & 0.215 & \textbf{0.243} & 0.219 & 0.249 & 0.237 & 0.287 & 0.214 & 0.252 & 0.207 & 0.247 & 0.221 & 0.254 & 0.208 & 0.250 & 0.237 & 0.296 & \underline{0.206} & 0.277 \\
			& 336 & \textbf{0.261} & \underline{0.289} & 0.275 & \underline{0.289} & 0.272 & \textbf{0.286} & 0.274 & 0.290 & 0.290 & 0.327 & 0.274 & 0.297 & \underline{0.262} & \underline{0.289} & 0.278 & 0.296 & 0.266 & 0.291 & 0.283 & 0.335 & 0.272 & 0.335 \\
			& 720 & \textbf{0.343} & 0.344 & 0.353 & \textbf{0.339} & 0.353 & \underline{0.340} & 0.352 & 0.341 & 0.367 & 0.380 & 0.350 & 0.345 & \underline{0.344} & 0.344 & 0.358 & 0.349 & 0.348 & 0.345 & 0.345 & 0.381 & 0.398 & 0.418 \\
			    \midrule
			\multirow{4}{*}{PEMS03} & 12 & \textbf{0.064} & \textbf{0.169} & 0.090 & 0.199 & 0.078 & 0.186 & 0.076 & 0.188 & 0.071 & 0.175 & \underline{0.065} & \textbf{0.169} & 0.069 & 0.176 & 0.071 & \underline{0.174} & 0.069 & 0.177 & 0.103 & 0.218 & 0.090 & 0.203 \\
			& 24 & \textbf{0.083} & \textbf{0.194} & 0.139 & 0.247 & 0.116 & 0.229 & 0.113 & 0.226 & 0.099 & 0.201 & \underline{0.087} & \underline{0.196} & 0.094 & 0.207 & 0.093 & 0.201 & 0.100 & 0.214 & 0.180 & 0.292 & 0.121 & 0.240 \\
			& 48 & \textbf{0.114} & \textbf{0.224} & 0.251 & 0.337 & 0.190 & 0.296 & 0.191 & 0.292 & 0.153 & 0.243 & 0.133 & 0.243 & 0.144 & 0.259 & \underline{0.125} & \underline{0.236} & 0.207 & 0.310 & 0.316 & 0.409 & 0.202 & 0.317 \\
			& 96 & \textbf{0.156} & \textbf{0.261} & 0.416 & 0.447 & 0.315 & 0.388 & 0.288 & 0.363 & 0.253 & 0.301 & 0.201 & 0.305 & 0.192 & 0.291 & \underline{0.164} & \underline{0.275} & 0.343 & 0.412 & 0.450 & 0.507 & 0.262 & 0.367 \\
			\midrule
			\multirow{4}{*}{PEMS04} & 12 & \textbf{0.069} & \textbf{0.171} & 0.107 & 0.217 & 0.100 & 0.211 & 0.092 & 0.204 & 0.077 & \underline{0.179} & \underline{0.076} & 0.180 & 0.081 & 0.190 & 0.078 & 0.183 & 0.079 & 0.189 & 0.114 & 0.227 & 0.098 & 0.218 \\
			& 24 & \textbf{0.083} & \textbf{0.190} & 0.176 & 0.281 & 0.140 & 0.248 & 0.128 & 0.243 & 0.091 & 0.195 & \underline{0.084} & \underline{0.193} & 0.105 & 0.220 & 0.095 & 0.205 & 0.098 & 0.212 & 0.187 & 0.296 & 0.131 & 0.256 \\
			& 48 & \textbf{0.106} & \textbf{0.217} & 0.329 & 0.390 & 0.231 & 0.322 & 0.213 & 0.315 & \underline{0.111} & \underline{0.218} & 0.115 & 0.224 & 0.144 & 0.261 & 0.120 & 0.233 & 0.180 & 0.297 & 0.318 & 0.402 & 0.205 & 0.326 \\
			& 96 & \textbf{0.132} & \textbf{0.244} & 0.577 & 0.530 & 0.388 & 0.434 & 0.307 & 0.384 & \underline{0.137} & \underline{0.247} & \underline{0.137} & 0.248 & 0.183 & 0.296 & 0.150 & 0.262 & 0.311 & 0.402 & 0.424 & 0.479 & 0.402 & 0.457 \\
			\midrule
			\multirow{4}{*}{PEMS07} & 12 & \textbf{0.054} & \textbf{0.149} & 0.082 & 0.187 & 0.074 & 0.181 & 0.073 & 0.184 & \underline{0.062} & \underline{0.159} & 0.063 & \underline{0.159} & \underline{0.062} & 0.162 & 0.067 & 0.165 & 0.065 & 0.167 & 0.115 & 0.242 & 0.094 & 0.200 \\
			& 24 & \textbf{0.069} & \textbf{0.169} & 0.138 & 0.244 & 0.113 & 0.221 & 0.111 & 0.219 & \underline{0.078} & \underline{0.178} & 0.081 & 0.183 & 0.086 & 0.192 & 0.088 & 0.190 & 0.095 & 0.206 & 0.210 & 0.329 & 0.139 & 0.247 \\
			& 48 & \underline{0.097} & \underline{0.196} & 0.271 & 0.342 & 0.197 & 0.292 & 0.237 & 0.328 & 0.102 & 0.203 & \textbf{0.093} & \textbf{0.192} & 0.128 & 0.234 & 0.110 & 0.215 & 0.156 & 0.270 & 0.398 & 0.458 & 0.311 & 0.369 \\
			& 96 & \underline{0.130} & 0.237 & 0.461 & 0.457 & 0.292 & 0.369 & 0.303 & 0.354 & 0.135 & \underline{0.231} & \textbf{0.117} & \textbf{0.217} & 0.176 & 0.268 & 0.139 & 0.245 & 0.257 & 0.357 & 0.594 & 0.553 & 0.396 & 0.442 \\
			\midrule
			\multirow{4}{*}{PEMS08} & 12 & \underline{0.077} & \textbf{0.172} & 0.099 & 0.206 & 0.107 & 0.221 & 0.091 & 0.201 & 0.078 & 0.181 & \textbf{0.076} & \underline{0.178} & 0.082 & 0.185 & 0.079 & 0.182 & 0.079 & 0.189 & 0.154 & 0.276 & 0.165 & 0.214 \\
			& 24 & \textbf{0.099} & \textbf{0.197} & 0.165 & 0.266 & 0.124 & 0.224 & 0.137 & 0.246 & \underline{0.102} & \underline{0.205} & 0.104 & 0.209 & 0.117 & 0.226 & 0.115 & 0.219 & 0.108 & 0.224 & 0.248 & 0.353 & 0.215 & 0.260 \\
			& 48 & \textbf{0.141} & \underline{0.233} & 0.316 & 0.373 & 0.304 & 0.371 & 0.265 & 0.343 & \underline{0.148} & 0.244 & 0.167 & \textbf{0.228} & 0.169 & 0.268 & 0.186 & 0.235 & 0.210 & 0.321 & 0.440 & 0.470 & 0.315 & 0.355 \\
			& 96 & \textbf{0.185} & \textbf{0.261} & 0.615 & 0.522 & 0.345 & 0.371 & 0.410 & 0.407 & 0.277 & 0.307 & 0.245 & 0.280 & 0.233 & 0.306 & \underline{0.221} & \underline{0.267} & 0.369 & 0.433 & 0.674 & 0.565 & 0.377 & 0.397 \\
			\bottomrule
	\end{tabular}}
\end{table*}
\FloatBarrier

The disaggregated results retain the broad main-paper pattern without implying
uniform dominance. NSTime is competitive on Electricity, Solar, Weather, and
PEMS, while TimeMosaic leads the longer ETTh2 settings and TimeBridge is often
stronger on Solar MAE. Reporting these cells separately prevents the averages
from obscuring horizon- and metric-specific exceptions.

\subsection{Few-Shot Forecasting Results}
\label{sec:few_shot}
The reduced-supervision experiment evaluates within-dataset performance when
only 5\% of each ETT training split is retained. We compare NSTime with
forecasting, language-model, and vision--language baselines on the four ETT
datasets. We base our comparative experiments on the experimental design of Time-VLM~\cite{timevlm}.
ETTh1 and ETTh2 are reported at $P\in\{96,192,336\}$ under this protocol, so
their averages cover three horizons, while ETTm1 and ETTm2 averages cover four. The corresponding results are reported in
Table~\ref{tab:few_shot}.

\begin{table}[h]
	\centering
	\caption{Few-shot forecasting with 5\% training data on the ETT
		benchmarks. Bold and underlined entries mark the best and second-best values
		across both panels. ETTh1 and ETTh2 averages cover three
		reported horizons.}
	\label{tab:few_shot}
	\scriptsize
	\setlength{\tabcolsep}{2.8pt}
	\renewcommand{\arraystretch}{1.02}
	\scalebox{0.95}{%
		\begin{tabular}{llcccccccccccccc}
			\toprule
			Dataset & $P$ & \multicolumn{2}{c}{NSTime} & \multicolumn{2}{c}{DTAF} & \multicolumn{2}{c}{Time-VLM} & \multicolumn{2}{c}{Time-LLM} & \multicolumn{2}{c}{GPT4TS} & \multicolumn{2}{c}{TimesNet} & \multicolumn{2}{c}{FEDformer} \\
			&  & MSE & MAE & MSE & MAE & MSE & MAE & MSE & MAE & MSE & MAE & MSE & MAE & MSE & MAE \\
			\midrule
			\multirow{4}{*}{ETTh1} & 96 & \underline{0.420} & \underline{0.439} & 0.501 & 0.483 & \textbf{0.417} & \textbf{0.435} & 0.483 & 0.464 & 0.543 & 0.506 & 0.892 & 0.625 & 0.593 & 0.529 \\
			& 192 & \underline{0.460} & \textbf{0.457} & 0.584 & 0.529 & \textbf{0.450} & \underline{0.458} & 0.629 & 0.540 & 0.748 & 0.580 & 0.940 & 0.665 & 0.652 & 0.563 \\
			& 336 & \textbf{0.453} & \textbf{0.458} & 0.607 & 0.541 & \underline{0.460} & \underline{0.465} & 0.768 & 0.626 & 0.754 & 0.595 & 0.945 & 0.653 & 0.731 & 0.594 \\
			& Avg & \underline{0.444} & \textbf{0.451} & 0.564 & 0.518 & \textbf{0.442} & \underline{0.453} & 0.627 & 0.543 & 0.682 & 0.560 & 0.926 & 0.648 & 0.659 & 0.562 \\
			\midrule
			\multirow{4}{*}{ETTh2} & 96 & \underline{0.315} & \underline{0.373} & 0.382 & 0.419 & \textbf{0.302} & \textbf{0.365} & 0.336 & 0.397 & 0.376 & 0.421 & 0.409 & 0.420 & 0.390 & 0.424 \\
			& 192 & \textbf{0.345} & \textbf{0.390} & 0.428 & 0.440 & \underline{0.361} & \underline{0.406} & 0.406 & 0.425 & 0.418 & 0.441 & 0.483 & 0.464 & 0.457 & 0.465 \\
			& 336 & \textbf{0.381} & \textbf{0.421} & 0.443 & 0.458 & \underline{0.398} & 0.434 & 0.405 & \underline{0.432} & 0.408 & 0.439 & 0.499 & 0.479 & 0.477 & 0.483 \\
			& Avg & \textbf{0.347} & \textbf{0.395} & 0.418 & 0.439 & \underline{0.354} & \underline{0.402} & 0.382 & 0.418 & 0.401 & 0.434 & 0.464 & 0.454 & 0.441 & 0.457 \\
			\midrule
			\multirow{5}{*}{ETTm1} & 96 & 0.361 & 0.386 & \textbf{0.312} & \textbf{0.350} & \underline{0.314} & \underline{0.357} & 0.316 & 0.377 & 0.386 & 0.405 & 0.606 & 0.518 & 0.628 & 0.544 \\
			& 192 & 0.358 & 0.385 & \underline{0.351} & \underline{0.375} & \textbf{0.343} & \textbf{0.373} & 0.450 & 0.464 & 0.440 & 0.438 & 0.681 & 0.539 & 0.666 & 0.566 \\
			& 336 & \underline{0.376} & 0.396 & 0.395 & \underline{0.394} & \textbf{0.373} & \textbf{0.391} & 0.450 & 0.424 & 0.485 & 0.459 & 0.786 & 0.597 & 0.807 & 0.628 \\
			& 720 & \underline{0.427} & 0.427 & \underline{0.427} & \textbf{0.418} & \textbf{0.425} & \underline{0.420} & 0.483 & 0.471 & 0.577 & 0.499 & 0.796 & 0.593 & 0.822 & 0.633 \\
			& Avg & 0.381 & 0.399 & \underline{0.371} & \textbf{0.384} & \textbf{0.364} & \underline{0.385} & 0.425 & 0.434 & 0.472 & 0.450 & 0.717 & 0.562 & 0.731 & 0.593 \\
			\midrule
			\multirow{5}{*}{ETTm2} & 96 & \underline{0.174} & 0.267 & 0.181 & 0.270 & \textbf{0.169} & \textbf{0.260} & \underline{0.174} & \underline{0.261} & 0.199 & 0.280 & 0.220 & 0.299 & 0.229 & 0.320 \\
			& 192 & 0.238 & 0.310 & 0.247 & 0.312 & \underline{0.224} & \underline{0.298} & \textbf{0.215} & \textbf{0.287} & 0.256 & 0.316 & 0.311 & 0.361 & 0.394 & 0.361 \\
			& 336 & 0.302 & 0.349 & 0.304 & 0.353 & \underline{0.282} & \underline{0.338} & \textbf{0.273} & \textbf{0.330} & 0.318 & 0.353 & 0.338 & 0.366 & 0.378 & 0.427 \\
			& 720 & \underline{0.383} & 0.400 & 0.389 & \underline{0.399} & \textbf{0.375} & \textbf{0.397} & 0.433 & 0.412 & 0.460 & 0.436 & 0.509 & 0.465 & 0.523 & 0.510 \\
			& Avg & \underline{0.274} & \underline{0.332} & 0.280 & 0.334 & \textbf{0.263} & \textbf{0.323} & \underline{0.274} & \textbf{0.323} & 0.308 & 0.346 & 0.345 & 0.373 & 0.381 & 0.405 \\
			\bottomrule
		\end{tabular}%
	}
	
	\scalebox{0.95}{%
		\begin{tabular}{llcccccccccccccc}
			\toprule
			Dataset & $P$ & \multicolumn{2}{c}{NSTime} & \multicolumn{2}{c}{Autoformer} & \multicolumn{2}{c}{Stationary} & \multicolumn{2}{c}{ETSformer} & \multicolumn{2}{c}{LightTS} & \multicolumn{2}{c}{Informer} & \multicolumn{2}{c}{Reformer} \\
			&  & MSE & MAE & MSE & MAE & MSE & MAE & MSE & MAE & MSE & MAE & MSE & MAE & MSE & MAE \\
			\midrule
			\multirow{4}{*}{ETTh1} & 96 & \underline{0.420} & \underline{0.439} & 0.681 & 0.570 & 0.952 & 0.650 & 1.169 & 0.832 & 1.483 & 0.910 & 1.225 & 0.812 & 1.198 & 0.795 \\
			& 192 & \underline{0.460} & \textbf{0.457} & 0.725 & 0.602 & 0.943 & 0.645 & 1.221 & 0.853 & 1.525 & 0.930 & 1.249 & 0.828 & 1.273 & 0.853 \\
			& 336 & \textbf{0.453} & \textbf{0.458} & 0.761 & 0.624 & 0.935 & 0.644 & 1.179 & 0.832 & 1.347 & 0.870 & 1.202 & 0.811 & 1.254 & 0.857 \\
			& Avg & \underline{0.444} & \textbf{0.451} & 0.722 & 0.599 & 0.943 & 0.646 & 1.190 & 0.839 & 1.452 & 0.903 & 1.225 & 0.817 & 1.242 & 0.835 \\
			\midrule
			\multirow{4}{*}{ETTh2} & 96 & \underline{0.315} & \underline{0.373} & 0.428 & 0.468 & 0.408 & 0.423 & 0.678 & 0.619 & 2.022 & 1.006 & 3.837 & 1.508 & 3.753 & 1.518 \\
			& 192 & \textbf{0.345} & \textbf{0.390} & 0.496 & 0.504 & 0.497 & 0.468 & 0.845 & 0.697 & 3.534 & 1.348 & 3.975 & 1.933 & 3.516 & 1.473 \\
			& 336 & \textbf{0.381} & \textbf{0.421} & 0.486 & 0.496 & 0.507 & 0.481 & 0.905 & 0.727 & 4.063 & 1.451 & 3.956 & 1.520 & 3.312 & 1.427 \\
			& Avg & \textbf{0.347} & \textbf{0.395} & 0.470 & 0.489 & 0.471 & 0.457 & 0.809 & 0.681 & 3.206 & 1.268 & 3.923 & 1.654 & 3.527 & 1.473 \\
			\midrule
			\multirow{5}{*}{ETTm1} & 96 & 0.361 & 0.386 & 0.726 & 0.578 & 0.823 & 0.587 & 1.031 & 0.747 & 1.048 & 0.733 & 1.130 & 0.775 & 1.234 & 0.798 \\
			& 192 & 0.358 & 0.385 & 0.750 & 0.591 & 0.844 & 0.591 & 1.087 & 0.766 & 1.097 & 0.756 & 1.150 & 0.788 & 1.287 & 0.839 \\
			& 336 & \underline{0.376} & 0.396 & 0.851 & 0.659 & 0.870 & 0.603 & 1.138 & 0.787 & 1.147 & 0.775 & 1.198 & 0.809 & 1.288 & 0.842 \\
			& 720 & \underline{0.427} & 0.427 & 0.857 & 0.655 & 0.893 & 0.611 & 1.245 & 0.831 & 1.200 & 0.799 & 1.175 & 0.794 & 1.247 & 0.828 \\
			& Avg & 0.381 & 0.399 & 0.796 & 0.621 & 0.857 & 0.598 & 1.125 & 0.783 & 1.123 & 0.766 & 1.163 & 0.792 & 1.264 & 0.827 \\
			\midrule
			\multirow{5}{*}{ETTm2} & 96 & \underline{0.174} & 0.267 & 0.232 & 0.322 & 0.238 & 0.316 & 0.404 & 0.485 & 1.108 & 0.772 & 3.599 & 1.478 & 3.883 & 1.545 \\
			& 192 & 0.238 & 0.310 & 0.291 & 0.357 & 0.298 & 0.349 & 0.479 & 0.521 & 1.317 & 0.850 & 3.578 & 1.475 & 3.553 & 1.484 \\
			& 336 & 0.302 & 0.349 & 0.478 & 0.517 & 0.353 & 0.380 & 0.552 & 0.555 & 1.415 & 0.879 & 3.561 & 1.473 & 3.446 & 1.460 \\
			& 720 & \underline{0.383} & 0.400 & 0.553 & 0.538 & 0.475 & 0.445 & 0.701 & 0.627 & 1.822 & 0.984 & 3.896 & 1.533 & 3.445 & 1.460 \\
			& Avg & \underline{0.274} & \underline{0.332} & 0.388 & 0.434 & 0.341 & 0.372 & 0.534 & 0.547 & 1.415 & 0.871 & 3.659 & 1.490 & 3.582 & 1.487 \\
			\bottomrule
		\end{tabular}%
	}
\end{table}

As shown in Table~\ref{tab:few_shot}, NSTime ranks among the top
three in both average MSE and MAE across all four ETT datasets
when trained from scratch using only 5\% of the training data.
Without external language or vision pretraining, NSTime achieves
the lowest average MSE and MAE on ETTh2 and the lowest average
MAE on ETTh1. These results demonstrate the competitiveness of
NSTime in few-shot forecasting.

\section{Ablation Study}
\label{app:detailed_ablation}
The ablation experiments presented in this appendix complement those reported in the main text.
\subsection{Core Ablation of NSF and CCTG Parameterization}
Table~\ref{ablation} compares Full NSTime with six variants on Solar and
ETTm2 at $P\in\{96,192,336,720\}$. The first two variants remove amplitude
or phase modulation from NSF. The other four test the lookup rule, channel
offsets, smoothing, and low-rank factors in CCTG.
For each dataset and horizon, we train all seven models separately
with a 96-step history.

\begin{table*}[!htbp]
    \centering
    \caption{Component ablations by forecast horizon.}
    \label{ablation}
    \setlength{\tabcolsep}{3.2pt}
    \renewcommand{\arraystretch}{1.20}
    \resizebox{\linewidth}{!}{%
    \begin{tabular}{@{}lc*{7}{cc}@{}}
    \toprule
    \multirow{3}{*}{Dataset} & \multirow{3}{*}{$P$}
    & \multicolumn{2}{c}{\multirow{2}{*}{\textbf{Full NSTime}}}
    & \multicolumn{4}{c}{\textbf{w/o NSF}}
    & \multicolumn{8}{c}{\textbf{w/o CCTG}} \\
    \cmidrule(lr){5-8}\cmidrule(lr){9-16}
    & & & & \multicolumn{2}{c}{w/o Amp} & \multicolumn{2}{c}{w/o Phase}
    & \multicolumn{2}{c}{Discrete Index} & \multicolumn{2}{c}{w/o offset $\delta$}
    & \multicolumn{2}{c}{w/o Smoothing} & \multicolumn{2}{c}{w/o low-rank} \\
    \cmidrule(lr){3-4}\cmidrule(lr){5-6}\cmidrule(lr){7-8}\cmidrule(lr){9-10}\cmidrule(lr){11-12}\cmidrule(lr){13-14}\cmidrule(lr){15-16}
    & & MSE & MAE & MSE & MAE & MSE & MAE & MSE & MAE & MSE & MAE & MSE & MAE & MSE & MAE \\
    \midrule
    \multirow{4}{*}{Solar} & 96 & \textbf{0.177} & \textbf{0.246} & 0.184 & 0.244 & 0.192 & 0.245 & 0.183 & 0.239 & 0.182 & 0.241 & 0.180 & 0.247 & 0.183 & 0.239 \\
     & 192 & \textbf{0.200} & \textbf{0.255} & 0.201 & 0.255 & 0.201 & 0.256 & 0.199 & 0.254 & 0.199 & 0.254 & 0.202 & 0.253 & 0.201 & 0.254 \\
     & 336 & \textbf{0.205} & \textbf{0.252} & 0.216 & 0.260 & 0.214 & 0.258 & 0.214 & 0.259 & 0.214 & 0.259 & 0.224 & 0.272 & 0.216 & 0.258 \\
     & 720 & \textbf{0.226} & \textbf{0.260} & 0.233 & 0.268 & 0.226 & 0.263 & 0.235 & 0.266 & 0.235 & 0.266 & 0.226 & 0.261 & 0.220 & 0.262 \\
    \midrule
    \multirow{4}{*}{ETTm2} & 96 & \textbf{0.163} & \textbf{0.245} & 0.163 & 0.246 & 0.163 & 0.246 & 0.163 & 0.245 & 0.163 & 0.245 & 0.163 & 0.246 & 0.165 & 0.249 \\
     & 192 & \textbf{0.226} & \textbf{0.288} & 0.225 & 0.287 & 0.226 & 0.288 & 0.225 & 0.288 & 0.225 & 0.288 & 0.227 & 0.289 & 0.228 & 0.290 \\
     & 336 & \textbf{0.286} & \textbf{0.326} & 0.285 & 0.327 & 0.284 & 0.327 & 0.283 & 0.327 & 0.283 & 0.327 & 0.286 & 0.327 & 0.287 & 0.329 \\
     & 720 & \textbf{0.385} & \textbf{0.387} & 0.398 & 0.396 & 0.399 & 0.397 & 0.392 & 0.394 & 0.392 & 0.394 & 0.400 & 0.397 & 0.386 & 0.391 \\
    \bottomrule
    \end{tabular}}
\end{table*}

On ETTm2, dense tables yield higher MSE and MAE than the displayed Full
reference at all four horizons. On Solar, the same change lowers MSE
from $0.226$ to $0.220$ at $P=720$ but increases MAE from $0.260$ to
$0.262$. The effect of smoothing also varies with the horizon. Its
removal raises Solar MSE from $0.205$ to $0.224$ at $P=336$, with
much smaller changes at the other three horizons.

\subsection{Decomposition Analysis}

A decomposition depth of $J=3$ generally yields the best forecasting performance across the evaluated datasets. We report only the final conclusion here and omit the detailed experimental analysis. Accordingly, all other experiments are conducted with $J=3$.

\begin{figure}[htbp]
	\centering
	\includegraphics[width=\linewidth]{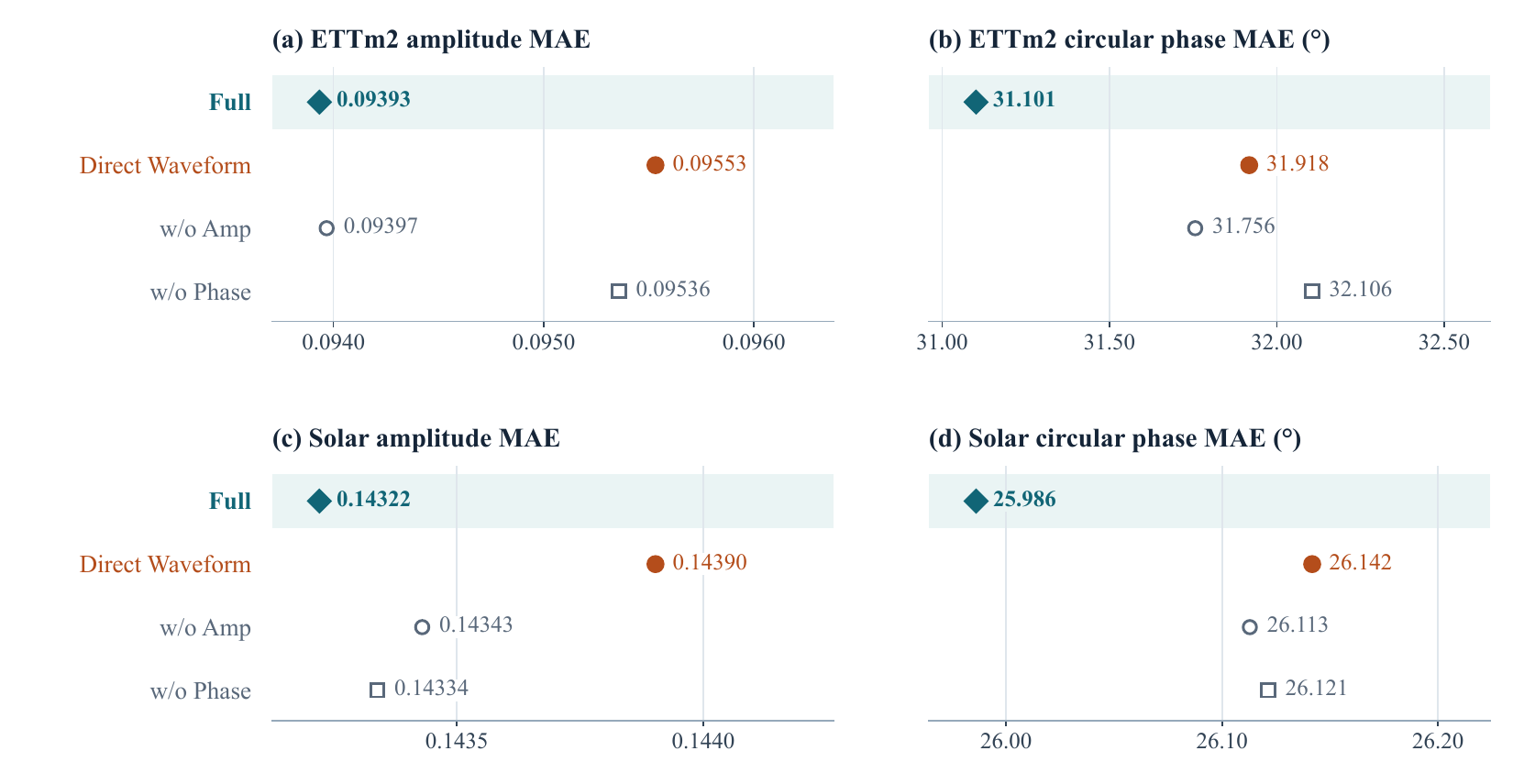}
	\caption{Forecast amplitude and phase errors on ETTm2 and Solar.}
\label{fig:forecast_amp_phase_errors}
\end{figure}

\section{Forecast Amplitude and Phase Errors}
\label{sec:forecast_amp_phase_errors}

For each test window and channel, we select the largest-magnitude FFT
bin from the mean-centered history after excluding the DC and Nyquist
bins. For pairs with a valid historical frequency, we fit a harmonic
with an intercept to the forecast and observed future at the same
frequency and on the same time grid. Amplitude MAE measures the mean
absolute difference between fitted amplitudes, while circular phase
MAE measures the mean shortest angular distance between fitted phases,
in degrees.

To avoid unreliable phase comparisons when the observed harmonic has
negligible amplitude, all variants share a phase evaluation mask
derived from the observed future. The mask retains pairs whose fitted
target amplitude is numerically nonzero and at least $0.1$ times the
temporal standard deviation of the corresponding target series.
Since phase is undefined at zero amplitude, a numerically zero
predicted amplitude is assigned a phase error of $180^\circ$ for
retained pairs.

Full has lower amplitude and circular phase MAE
than Direct Waveform at each horizon (Fig.~\ref{fig:forecast_amp_phase_errors}).
On ETTm2, the respective means fall from $0.09553$ to $0.09393$ and from
$31.918^\circ$ to $31.101^\circ$. On Solar, they fall from $0.14390$ to
$0.14322$ and from $26.142^\circ$ to $25.986^\circ$. These results suggest that explicit AM--PM modeling
captures future amplitude variations and phase shifts
in recurring patterns more accurately than direct waveform
generation, enabling more effective modeling of temporal
pattern deformation.

\section{CCTG Module Analysis and Statistical Non-Stationarity Diagnostics}
\label{app:transfer_scope}
This section mirrors the two analyses that follow the main-paper drift study.
First, we distinguish a controlled CycleNet replacement from broader CCTG
augmentation experiments. Second, we use ADF and KPSS post hoc to relate NSF
gains to broader statistical non-stationarity.

\subsection{CCTG Module Analysis and Compatibility Beyond NSTime}
The main paper uses a parameter- and protocol-matched RCF-to-CCTG replacement
in CycleNet to evaluate the combined change from discrete lookup to continuous,
channel-aligned cyclic access. RCF reads a recurrent-cycle table at discrete
integer indices and has neither fractional cyclic access nor learnable
channel-specific coordinate offsets. CCTG keeps the same table length and
capacity but jointly adds circular interpolation and channel-specific offsets.
We complement this controlled test by inserting CCTG into eight heterogeneous
forecasting backbones. Table~\ref{tab:cctg_transfer_full} reports every horizon
and evaluates empirical compatibility beyond NSTime.

In the controlled CycleNet replacement, CCTG improves MSE in 14 of 16
dataset--horizon settings and ties in two. For MAE, it improves 12 settings,
ties two, and is slightly worse in two. 
The broader experiment examines augmentation across recurrent-cycle,
query-based, patch-based, linear, filtering, and Transformer backbones. CCTG
improves MSE in 116 of 128 backbone--dataset--horizon comparisons (nine ties,
three reversals) and MAE in 108 of 128 (12 ties, eight reversals), with
improvements represented across all eight backbones. This provides broad
compatibility evidence in the tested implementations, not a guarantee of
architecture-independent improvement. 

\begin{table*}[h]
	\centering
	\caption{Per-horizon results before and after CCTG augmentation. Within
		each adjacent backbone and augmented pair, bold marks the lower MSE or
		MAE for the same dataset and horizon.}
	\label{tab:cctg_transfer_full}%
	\scalebox{0.53}{
		\begin{tabular}{cc|cccc|cccc|cccc|cccc}
			\toprule
			Dataset & $P$ & \multicolumn{2}{c}{CycleNet+RCF} & \multicolumn{2}{c|}{CycleNet+CCTG} & \multicolumn{2}{c}{TQNet+TQ\&MHA} & \multicolumn{2}{c|}{TQNet+CCTG} & \multicolumn{2}{c}{PatchTST} & \multicolumn{2}{c|}{PatchTST+CCTG} & \multicolumn{2}{c}{DLinear} & \multicolumn{2}{c}{DLinear+CCTG} \\
			\midrule
			& & \multicolumn{1}{c}{MSE} & MAE   & MSE   & \multicolumn{1}{c|}{MAE} & MSE   & MAE   & MSE   & \multicolumn{1}{c|}{MAE} & MSE   & MAE   & MSE   & \multicolumn{1}{c|}{MAE} & MSE   & MAE   & MSE   & MAE \\
			\midrule
			ETTh1 & 96 & 0.383 & \textbf{0.393} & \textbf{0.380} & 0.395 & 0.373 & \textbf{0.393} & \textbf{0.372} & \textbf{0.393} & 0.377 & 0.396 & \textbf{0.373} & \textbf{0.393} & 0.381 & 0.393 & \textbf{0.369} & \textbf{0.391} \\
			ETTh1 & 192 & 0.432 & \textbf{0.421} & \textbf{0.428} & 0.422 & 0.430 & 0.427 & \textbf{0.426} & \textbf{0.422} & \textbf{0.432} & \textbf{0.423} & \textbf{0.432} & 0.424 & 0.431 & 0.434 & \textbf{0.411} & \textbf{0.419} \\
			ETTh1 & 336 & 0.474 & 0.443 & \textbf{0.464} & \textbf{0.439} & 0.476 & 0.446 & \textbf{0.466} & \textbf{0.442} & \textbf{0.481} & 0.452 & \textbf{0.481} & \textbf{0.439} & 0.475 & 0.450 & \textbf{0.446} & \textbf{0.441} \\
			ETTh1 & 720 & 0.472 & 0.466 & \textbf{0.470} & \textbf{0.460} & 0.486 & 0.475 & \textbf{0.479} & \textbf{0.466} & 0.489 & 0.477 & \textbf{0.478} & \textbf{0.471} & 0.497 & 0.494 & \textbf{0.467} & \textbf{0.481} \\
			ETTh1 & Avg & 0.440 & 0.431 & \textbf{0.436} & \textbf{0.429} & 0.441 & 0.435 & \textbf{0.436} & \textbf{0.431} & 0.445 & 0.437 & \textbf{0.441} & \textbf{0.432} & 0.446 & 0.443 & \textbf{0.423} & \textbf{0.433} \\
			\midrule
			ETTh2 & 96 & 0.289 & 0.338 & \textbf{0.288} & \textbf{0.337} & 0.290 & 0.342 & \textbf{0.289} & \textbf{0.341} & \textbf{0.283} & \textbf{0.336} & \textbf{0.283} & \textbf{0.336} & 0.317 & 0.374 & \textbf{0.308} & \textbf{0.366} \\
			ETTh2 & 192 & \textbf{0.374} & \textbf{0.393} & \textbf{0.374} & \textbf{0.393} & 0.369 & 0.392 & \textbf{0.360} & \textbf{0.387} & 0.367 & 0.389 & \textbf{0.364} & \textbf{0.388} & 0.412 & 0.438 & \textbf{0.388} & \textbf{0.412} \\
			ETTh2 & 336 & 0.436 & 0.441 & \textbf{0.424} & \textbf{0.435} & \textbf{0.412} & \textbf{0.428} & \textbf{0.412} & 0.431 & \textbf{0.413} & \textbf{0.426} & \textbf{0.413} & \textbf{0.426} & 0.550 & 0.514 & \textbf{0.547} & \textbf{0.510} \\
			ETTh2 & 720 & \textbf{0.457} & 0.462 & \textbf{0.457} & \textbf{0.461} & 0.426 & \textbf{0.444} & \textbf{0.425} & \textbf{0.444} & 0.425 & 0.443 & \textbf{0.424} & \textbf{0.442} & 0.813 & 0.648 & \textbf{0.647} & \textbf{0.571} \\
			ETTh2 & Avg & 0.389 & 0.409 & \textbf{0.386} & \textbf{0.407} & 0.374 & 0.402 & \textbf{0.372} & \textbf{0.401} & 0.372 & 0.399 & \textbf{0.371} & \textbf{0.398} & 0.523 & 0.494 & \textbf{0.473} & \textbf{0.465} \\
			\midrule
			PEMS03 & 12 & 0.069 & \textbf{0.176} & \textbf{0.068} & \textbf{0.176} & 0.063 & 0.169 & \textbf{0.061} & \textbf{0.164} & 0.085 & 0.196 & \textbf{0.074} & \textbf{0.185} & 0.103 & 0.218 & \textbf{0.074} & \textbf{0.182} \\
			PEMS03 & 24 & 0.094 & 0.207 & \textbf{0.092} & \textbf{0.204} & 0.084 & 0.190 & \textbf{0.083} & \textbf{0.188} & 0.127 & 0.241 & \textbf{0.106} & \textbf{0.223} & 0.180 & 0.292 & \textbf{0.105} & \textbf{0.213} \\
			PEMS03 & 48 & 0.144 & 0.259 & \textbf{0.141} & \textbf{0.255} & 0.131 & 0.238 & \textbf{0.118} & \textbf{0.224} & 0.195 & 0.302 & \textbf{0.152} & \textbf{0.265} & 0.316 & 0.409 & \textbf{0.155} & \textbf{0.257} \\
			PEMS03 & 96 & 0.192 & 0.291 & \textbf{0.190} & \textbf{0.290} & 0.160 & 0.264 & \textbf{0.158} & \textbf{0.257} & 0.250 & 0.350 & \textbf{0.205} & \textbf{0.303} & 0.450 & 0.507 & \textbf{0.199} & \textbf{0.292} \\
			PEMS03 & Avg & 0.125 & 0.233 & \textbf{0.123} & \textbf{0.231} & 0.110 & 0.215 & \textbf{0.105} & \textbf{0.208} & 0.164 & 0.272 & \textbf{0.134} & \textbf{0.244} & 0.262 & 0.357 & \textbf{0.133} & \textbf{0.236} \\
			\midrule
			PEMS04 & 12 & 0.081 & 0.190 & \textbf{0.077} & \textbf{0.184} & 0.072 & 0.176 & \textbf{0.070} & \textbf{0.171} & 0.099 & 0.212 & \textbf{0.088} & \textbf{0.200} & 0.114 & 0.227 & \textbf{0.087} & \textbf{0.198} \\
			PEMS04 & 24 & 0.105 & 0.220 & \textbf{0.099} & \textbf{0.213} & 0.089 & 0.197 & \textbf{0.084} & \textbf{0.187} & 0.143 & 0.259 & \textbf{0.118} & \textbf{0.234} & 0.187 & 0.296 & \textbf{0.111} & \textbf{0.222} \\
			PEMS04 & 48 & 0.144 & 0.261 & \textbf{0.137} & \textbf{0.255} & 0.111 & 0.222 & \textbf{0.097} & \textbf{0.206} & 0.216 & 0.323 & \textbf{0.163} & \textbf{0.281} & 0.318 & 0.402 & \textbf{0.153} & \textbf{0.262} \\
			PEMS04 & 96 & 0.183 & 0.296 & \textbf{0.171} & \textbf{0.287} & 0.139 & 0.251 & \textbf{0.109} & \textbf{0.221} & 0.271 & 0.368 & \textbf{0.200} & \textbf{0.311} & 0.424 & 0.479 & \textbf{0.189} & \textbf{0.293} \\
			PEMS04 & Avg & 0.128 & 0.242 & \textbf{0.121} & \textbf{0.235} & 0.103 & 0.212 & \textbf{0.090} & \textbf{0.196} & 0.182 & 0.291 & \textbf{0.142} & \textbf{0.257} & 0.261 & 0.351 & \textbf{0.135} & \textbf{0.244} \\
			\midrule
			Dataset & $P$ & \multicolumn{2}{c}{TimeBridge} & \multicolumn{2}{c}{TimeBridge+CCTG} & \multicolumn{2}{c}{FilterNet} & \multicolumn{2}{c}{FilterNet+CCTG} & \multicolumn{2}{c}{Autoformer} & \multicolumn{2}{c}{Autoformer+CCTG} & \multicolumn{2}{c}{iTransformer} & \multicolumn{2}{c}{iTransformer+CCTG} \\
			& & MSE   & MAE   & MSE   & MAE   & MSE   & MAE   & MSE   & MAE   & MSE   & MAE   & MSE   & MAE   & MSE   & MAE   & MSE   & MAE \\
			\midrule
			ETTh1 & 96 & 0.383 & 0.389 & \textbf{0.382} & \textbf{0.388} & 0.377 & 0.397 & \textbf{0.375} & \textbf{0.395} & 0.376 & 0.423 & \textbf{0.365} & \textbf{0.417} & 0.386 & \textbf{0.401} & \textbf{0.384} & \textbf{0.401} \\
			ETTh1 & 192 & 0.436 & 0.422 & \textbf{0.431} & \textbf{0.419} & 0.444 & 0.434 & \textbf{0.432} & \textbf{0.429} & 0.438 & 0.450 & \textbf{0.405} & \textbf{0.438} & 0.438 & \textbf{0.430} & \textbf{0.434} & \textbf{0.430} \\
			ETTh1 & 336 & 0.484 & 0.450 & \textbf{0.471} & \textbf{0.439} & 0.515 & 0.468 & \textbf{0.492} & \textbf{0.459} & 0.544 & 0.515 & \textbf{0.523} & \textbf{0.510} & 0.478 & \textbf{0.450} & \textbf{0.476} & 0.451 \\
			ETTh1 & 720 & 0.480 & 0.471 & \textbf{0.479} & \textbf{0.469} & 0.527 & 0.504 & \textbf{0.469} & \textbf{0.463} & 0.537 & 0.530 & \textbf{0.500} & \textbf{0.511} & 0.475 & \textbf{0.469} & \textbf{0.472} & \textbf{0.469} \\
			ETTh1 & Avg & 0.446 & 0.433 & \textbf{0.441} & \textbf{0.429} & 0.466 & 0.451 & \textbf{0.442} & \textbf{0.437} & 0.474 & 0.480 & \textbf{0.448} & \textbf{0.469} & 0.444 & \textbf{0.438} & \textbf{0.442} & \textbf{0.438} \\
			\midrule
			ETTh2 & 96 & 0.289 & 0.334 & \textbf{0.288} & \textbf{0.333} & 0.293 & 0.343 & \textbf{0.288} & \textbf{0.338} & 0.264 & 0.346 & \textbf{0.261} & \textbf{0.345} & 0.301 & \textbf{0.350} & \textbf{0.300} & \textbf{0.350} \\
			ETTh2 & 192 & 0.366 & 0.384 & \textbf{0.365} & \textbf{0.383} & 0.370 & 0.394 & \textbf{0.367} & \textbf{0.391} & 0.307 & 0.373 & \textbf{0.302} & \textbf{0.370} & 0.373 & 0.397 & \textbf{0.372} & \textbf{0.396} \\
			ETTh2 & 336 & 0.415 & 0.421 & \textbf{0.414} & \textbf{0.420} & 0.421 & 0.435 & \textbf{0.415} & \textbf{0.430} & 0.458 & 0.466 & \textbf{0.444} & \textbf{0.458} & \textbf{0.417} & \textbf{0.428} & \textbf{0.417} & \textbf{0.428} \\
			ETTh2 & 720 & \textbf{0.416} & \textbf{0.434} & 0.421 & 0.436 & \textbf{0.435} & \textbf{0.449} & 0.436 & 0.450 & 0.445 & 0.469 & \textbf{0.441} & \textbf{0.446} & \textbf{0.422} & \textbf{0.443} & \textbf{0.422} & \textbf{0.443} \\
			ETTh2 & Avg & \textbf{0.372} & \textbf{0.393} & \textbf{0.372} & \textbf{0.393} & 0.380 & 0.405 & \textbf{0.377} & \textbf{0.402} & 0.369 & 0.414 & \textbf{0.362} & \textbf{0.405} & \textbf{0.378} & 0.405 & \textbf{0.378} & \textbf{0.404} \\
			\midrule
			ETTm1 & 96 & 0.312 & 0.339 & \textbf{0.302} & \textbf{0.337} & 0.318 & 0.358 & \textbf{0.311} & \textbf{0.356} & 0.429 & 0.442 & \textbf{0.396} & \textbf{0.425} & 0.337 & 0.369 & \textbf{0.330} & \textbf{0.366} \\
			ETTm1 & 192 & 0.370 & 0.371 & \textbf{0.359} & \textbf{0.370} & 0.362 & 0.384 & \textbf{0.354} & \textbf{0.380} & 0.643 & 0.627 & \textbf{0.508} & \textbf{0.469} & 0.380 & 0.391 & \textbf{0.372} & \textbf{0.386} \\
			ETTm1 & 336 & 0.400 & \textbf{0.393} & \textbf{0.398} & 0.394 & 0.394 & 0.405 & \textbf{0.392} & \textbf{0.401} & 0.653 & 0.544 & \textbf{0.488} & \textbf{0.479} & 0.414 & 0.422 & \textbf{0.405} & \textbf{0.408} \\
			ETTm1 & 720 & 0.472 & 0.435 & \textbf{0.466} & \textbf{0.433} & \textbf{0.454} & 0.441 & 0.455 & \textbf{0.434} & 0.710 & 0.567 & \textbf{0.506} & \textbf{0.488} & 0.482 & 0.451 & \textbf{0.469} & \textbf{0.445} \\
			ETTm1 & Avg & 0.389 & 0.385 & \textbf{0.381} & \textbf{0.384} & 0.382 & 0.397 & \textbf{0.378} & \textbf{0.393} & 0.609 & 0.545 & \textbf{0.475} & \textbf{0.465} & 0.403 & 0.408 & \textbf{0.394} & \textbf{0.401} \\
			\midrule
			ETTm2 & 96 & 0.175 & 0.254 & \textbf{0.173} & \textbf{0.252} & 0.175 & 0.257 & \textbf{0.162} & \textbf{0.245} & 0.231 & 0.315 & \textbf{0.203} & \textbf{0.284} & 0.184 & 0.269 & \textbf{0.176} & \textbf{0.260} \\
			ETTm2 & 192 & 0.240 & 0.298 & \textbf{0.238} & \textbf{0.297} & 0.240 & 0.301 & \textbf{0.226} & \textbf{0.288} & 0.284 & 0.339 & \textbf{0.256} & \textbf{0.315} & 0.254 & 0.314 & \textbf{0.243} & \textbf{0.305} \\
			ETTm2 & 336 & 0.302 & 0.338 & \textbf{0.300} & \textbf{0.337} & 0.295 & 0.337 & \textbf{0.284} & \textbf{0.327} & 0.338 & 0.370 & \textbf{0.309} & \textbf{0.348} & 0.319 & 0.354 & \textbf{0.309} & \textbf{0.345} \\
			ETTm2 & 720 & 0.402 & 0.395 & \textbf{0.398} & \textbf{0.392} & 0.392 & 0.394 & \textbf{0.386} & \textbf{0.389} & 0.433 & 0.420 & \textbf{0.404} & \textbf{0.401} & 0.419 & 0.410 & \textbf{0.410} & \textbf{0.403} \\
			ETTm2 & Avg & 0.280 & 0.321 & \textbf{0.277} & \textbf{0.320} & 0.276 & 0.322 & \textbf{0.265} & \textbf{0.312} & 0.322 & 0.361 & \textbf{0.293} & \textbf{0.337} & 0.294 & 0.337 & \textbf{0.285} & \textbf{0.328} \\
			\bottomrule
	\end{tabular}}
\end{table*}%

\subsection{Relationship to Generic Statistical Non-Stationarity}
\label{sec:ns_diagnostic}
We use the four ETT datasets and Weather to examine how NSF gains vary with statistical non-stationarity.

\noindent\textbf{Diagnostic criteria.}
For each 96-step input window and variable, we apply ADF and KPSS.
An ADF $p$-value above $0.05$ indicates insufficient evidence to reject
the unit-root null. A KPSS $p$-value at or below $0.05$ leads to
rejection of the stationarity null. For constant inputs, the evaluation
code assigns both tests a value of 1. We omit failed tests only from
summaries that require them.

\begin{table}[!t]
    \centering
    \caption{\textbf{NSF gains by forecast horizon.} D denotes diagnosed pairs and C
    the remaining valid pairs. Share is the percentage in D. We compare Full with the
    same model after masking NSF at inference.}
    \label{tab:nonstationary_appendix}
    \footnotesize
    \setlength{\tabcolsep}{3.5pt}
    \renewcommand{\arraystretch}{1.02}
    \begin{tabular*}{\linewidth}{@{\extracolsep{\fill}}llrrrrrrrrr@{}}
        \toprule
        & & \multicolumn{3}{c}{ADF $>0.05$}
        & \multicolumn{3}{c}{KPSS $\leq0.05$}
        & \multicolumn{3}{c}{ADF$\cap$KPSS} \\
        \cmidrule(lr){3-5}\cmidrule(lr){6-8}\cmidrule(l){9-11}
        Dataset & $P$ & Share & Gain (D) & Gain (C)
        & Share & Gain (D) & Gain (C)
        & Share & Gain (D) & Gain (C) \\
        \midrule
        \multirow{4}{*}{ETTh1} & 96 & 17.83 & 10.35 & 15.74 & 15.98 & 9.12 & 15.86 & 9.71 & 10.55 & 15.24 \\
         & 192 & 17.89 & 7.26 & 14.16 & 15.59 & 7.09 & 14.00 & 9.70 & 7.15 & 13.55 \\
         & 336 & 18.13 & 5.41 & 14.35 & 15.44 & 6.13 & 13.94 & 9.92 & 4.91 & 13.59 \\
         & 720 & 15.61 & 6.03 & 15.64 & 13.39 & 6.60 & 15.30 & 8.16 & 5.31 & 14.92 \\
        \midrule
        \multirow{4}{*}{ETTh2} & 96 & 27.95 & 11.11 & 6.43 & 31.78 & 11.03 & 6.20 & 20.67 & 11.99 & 6.63 \\
         & 192 & 27.69 & 7.54 & 3.75 & 30.96 & 7.52 & 3.58 & 20.41 & 8.39 & 3.88 \\
         & 336 & 25.29 & 6.16 & 2.11 & 29.30 & 5.81 & 2.02 & 18.65 & 6.86 & 2.28 \\
         & 720 & 23.59 & 6.00 & 2.24 & 27.44 & 5.67 & 2.17 & 17.23 & 6.78 & 2.37 \\
        \midrule
        \multirow{4}{*}{ETTm1} & 96 & 87.97 & 18.83 & 7.37 & 58.56 & 19.06 & 15.18 & 54.10 & 19.79 & 14.70 \\
         & 192 & 87.89 & 14.43 & 6.09 & 58.59 & 15.23 & 10.86 & 54.09 & 15.64 & 10.81 \\
         & 336 & 88.07 & 17.20 & 7.40 & 58.78 & 17.34 & 14.17 & 54.33 & 17.86 & 13.86 \\
         & 720 & 88.20 & 17.71 & 7.99 & 59.02 & 18.09 & 14.37 & 54.58 & 18.57 & 14.15 \\
        \midrule
        \multirow{4}{*}{ETTm2} & 96 & 64.10 & 14.18 & 16.15 & 51.49 & 21.28 & 8.10 & 38.37 & 21.62 & 10.69 \\
         & 192 & 64.12 & 15.10 & 11.97 & 51.49 & 17.59 & 10.14 & 38.39 & 18.36 & 11.25 \\
         & 336 & 64.26 & 8.95 & 6.46 & 51.65 & 10.25 & 5.72 & 38.50 & 10.82 & 6.33 \\
         & 720 & 64.10 & 6.16 & 5.31 & 51.31 & 7.22 & 4.42 & 38.24 & 7.21 & 5.01 \\
        \midrule
        \multirow{4}{*}{Weather} & 96 & 80.37 & 9.02 & 8.97 & 71.99 & 5.14 & 18.95 & 60.66 & 4.54 & 15.91 \\
         & 192 & 80.31 & 4.73 & 7.08 & 71.99 & 2.27 & 12.71 & 60.62 & 1.62 & 10.69 \\
         & 336 & 80.30 & 7.34 & 13.50 & 72.01 & 7.06 & 12.41 & 60.63 & 5.15 & 13.80 \\
         & 720 & 80.22 & 3.02 & 5.77 & 72.03 & 3.90 & 2.68 & 60.57 & 3.42 & 3.79 \\
        \bottomrule
    \end{tabular*}
\end{table}

\noindent\textbf{Diagnostic--gain relationship.}
Table~\ref{tab:nonstationary_appendix} shows positive gains on both D
and C for all three criteria at every horizon. For ADF$\cap$KPSS,
the gain on D exceeds that on C at each horizon on ETTh2, ETTm1,
and ETTm2. ETTh1 and Weather show the opposite ordering at all four horizons.

\begin{figure*}[!t]
    \centering
    \begin{subfigure}{0.5\textwidth}
        \centering
        \includegraphics[width=\linewidth]{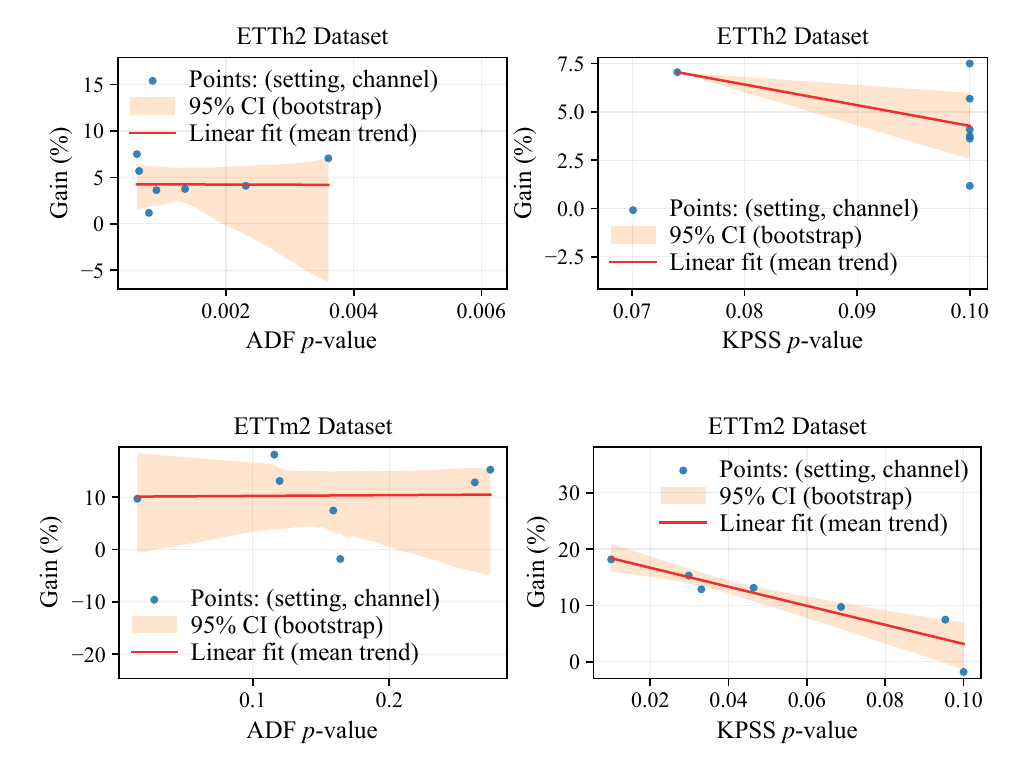}
        \caption{}
        \label{fig:gain_ns_ettm1}
    \end{subfigure}
    \begin{subfigure}{0.49\textwidth}
        \centering
        \includegraphics[width=\linewidth]{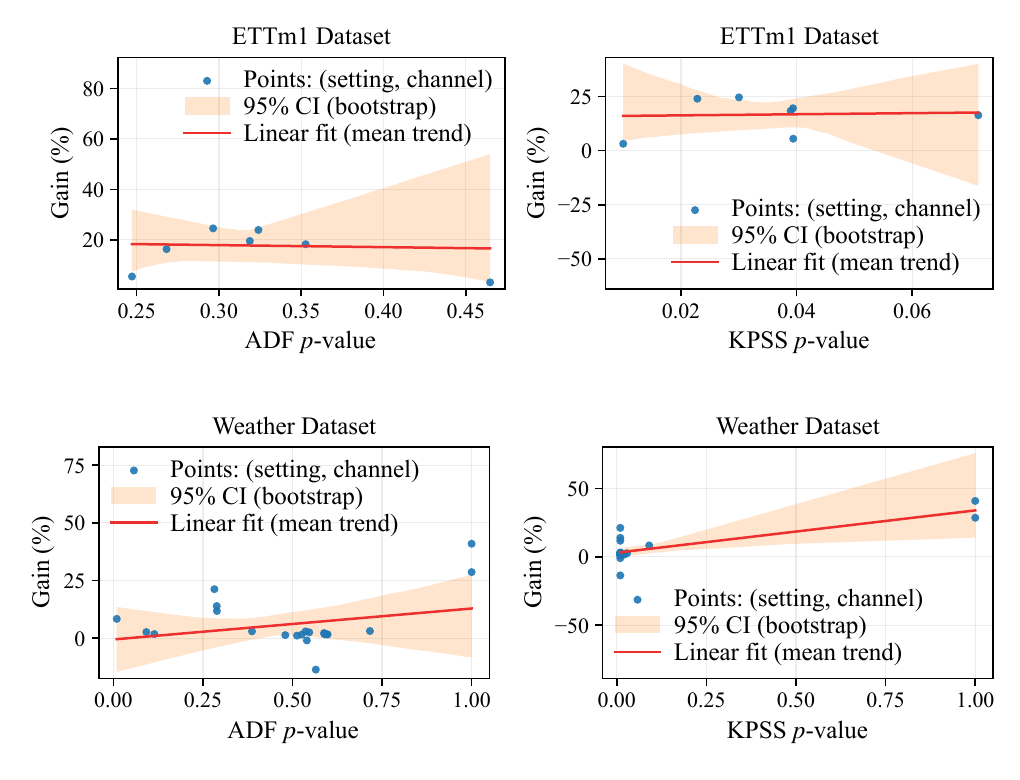}
        \caption{}
        \label{fig:gain_ns_weather}
    \end{subfigure}
    \caption{Variable--setting-level associations between statistical
        non-stationarity diagnostics and NSF forecasting gains. Each point
        averages one channel over $P\in\{96,192,336,720\}$. For each panel,
        we resample the channel-level pairs $(p,\mathrm{Gain})$ 1,000 times. Red lines show the mean of the fitted lines,
        and shading shows their pointwise 95\% bootstrap intervals.}
    \label{fig:gain_vs_nonstationarity}
\end{figure*}

For each variable, we compute the median $p$-value and mean gain across
windows at each horizon, then average each quantity equally over horizons.
In the four datasets shown in Fig.~\ref{fig:gain_vs_nonstationarity},
39 of 42 variables have positive mean gains. One ETTm2 variable and
two Weather variables have negative mean gains. All seven ETTh1 variables
have positive mean gains. For each diagnostic, the fitted slope changes
sign across datasets. These results suggest that NSF effectively improves forecasting accuracy across time series with diverse non-stationary characteristics, while the magnitude of its gains is difficult to explain solely by the statistical non-stationarity captured by conventional stationarity tests.

\section{Efficiency, Stability, and Qualitative Analysis}
\label{app:efficiency_visual}
We close with three complementary checks. They cover computational cost,
multi-seed dispersion, and the AM--PM components generated at successive decomposition levels.

\begin{table*}[!t]
	\centering
	\caption{Efficiency on ETTh1. The input sequence length is set to $S=512$, the prediction horizon to $P=96$, the number of variables to $C=7$, and the batch size to 1. Latency is the mean $\pm$ standard deviation
		of 400 forward passes on one RTX~4090.}
	\label{tab:complexity}
	\small
	\setlength{\tabcolsep}{8pt}
	\renewcommand{\arraystretch}{1.10}
	\resizebox{0.69\textwidth}{!}{%
		\begin{tabular}{lccc}
			\toprule
			\textbf{Model} & \textbf{Params (M)}
			& \textbf{FLOPs (G)}
			& \textbf{Latency (ms)} \\
			\midrule
			DLinear      & 0.098 & 0.00147 & $0.159 \pm 0.021$ \\
			Autoformer   & 1.467 & 1.15686 & $12.790 \pm 1.637$ \\
			FEDformer    & 3.040 & 1.15113 & $45.624 \pm 3.395$ \\
			iTransformer & 0.277 & 0.00628 & $1.104 \pm 0.072$ \\
			TimeBridge   & 0.542 & 0.08050 & $2.255 \pm 0.138$ \\
			CycleNet     & 0.049 & 0.00072 & $0.250 \pm 0.022$ \\
			TQNet        & 1.888 & 0.02655 & $0.545 \pm 0.127$ \\
			NSTime       & 0.450 & 0.00681 & $5.248 \pm 1.007$ \\
			\bottomrule
		\end{tabular}%
	}
\end{table*}
\subsection{Efficiency Analysis}
% 原表格保持不变

As shown in Table~\ref{tab:complexity}, NSTime requires
0.450M parameters and 0.00681G FLOPs, with an average
inference latency of 5.248 ms. Its FLOPs are comparable
to those of iTransformer, while its parameter count and
computational cost are lower than those of Autoformer,
FEDformer, TimeBridge, and TQNet.

\subsection{Stability Analysis} \label{stable}
Table~\ref{tab:seed_stability} reports the forecasting performance of NSTime across different random seeds.

\begin{table*}[!htbp]
	\centering
	\caption{Three-seed stability. Avg is calculated over the four horizons
		separately for each seed. The final columns report the mean $\pm$
		sample standard deviation across the three seeds. Statistics are
		calculated before display rounding.}
	\label{tab:seed_stability}
	\scalebox{0.75}{%
		\begin{tabular}{c|c|cc|cc|cc|cc}
			\toprule
			Dataset & $P$
			& \multicolumn{2}{c|}{2024}
			& \multicolumn{2}{c|}{2025}
			& \multicolumn{2}{c|}{2026}
			& \multicolumn{2}{c}{mean $\pm$ std} \\
			& & MSE & MAE & MSE & MAE & MSE & MAE & MSE & MAE \\
			\midrule
			\multirow{5}{*}{ETTh1}
			& 96  & 0.363 & 0.388 & 0.362 & 0.389 & 0.362 & 0.389 & $0.3623\pm0.0006$ & $0.3887\pm0.0006$ \\
			& 192 & 0.406 & 0.416 & 0.404 & 0.415 & 0.404 & 0.416 & $0.4049\pm0.0010$ & $0.4156\pm0.0004$ \\
			& 336 & 0.450 & 0.438 & 0.462 & 0.445 & 0.461 & 0.446 & $0.4578\pm0.0067$ & $0.4430\pm0.0044$ \\
			& 720 & 0.456 & 0.462 & 0.457 & 0.458 & 0.460 & 0.463 & $0.4575\pm0.0021$ & $0.4611\pm0.0023$ \\
			& Avg & 0.419 & 0.426 & 0.421 & 0.427 & 0.422 & 0.428 & $0.4206\pm0.0016$ & $0.4271\pm0.0012$ \\
			\midrule
			\multirow{5}{*}{ETTh2}
			& 96  & 0.281 & 0.337 & 0.281 & 0.335 & 0.283 & 0.337 & $0.2815\pm0.0013$ & $0.3363\pm0.0009$ \\
			& 192 & 0.359 & 0.389 & 0.373 & 0.396 & 0.362 & 0.388 & $0.3645\pm0.0073$ & $0.3909\pm0.0040$ \\
			& 336 & 0.418 & 0.430 & 0.413 & 0.427 & 0.421 & 0.431 & $0.4174\pm0.0042$ & $0.4293\pm0.0020$ \\
			& 720 & 0.425 & 0.442 & 0.465 & 0.464 & 0.460 & 0.460 & $0.4502\pm0.0220$ & $0.4552\pm0.0117$ \\
			& Avg & 0.371 & 0.400 & 0.383 & 0.405 & 0.382 & 0.404 & $0.3784\pm0.0067$ & $0.4029\pm0.0031$ \\
			\midrule
			\multirow{5}{*}{ETTm1}
			& 96  & 0.303 & 0.352 & 0.305 & 0.354 & 0.319 & 0.366 & $0.3091\pm0.0088$ & $0.3571\pm0.0075$ \\
			& 192 & 0.344 & 0.377 & 0.345 & 0.377 & 0.346 & 0.378 & $0.3451\pm0.0010$ & $0.3773\pm0.0005$ \\
			& 336 & 0.379 & 0.402 & 0.376 & 0.402 & 0.378 & 0.402 & $0.3778\pm0.0014$ & $0.4018\pm0.0003$ \\
			& 720 & 0.436 & 0.438 & 0.433 & 0.437 & 0.436 & 0.439 & $0.4349\pm0.0020$ & $0.4380\pm0.0008$ \\
			& Avg & 0.366 & 0.392 & 0.365 & 0.392 & 0.370 & 0.396 & $0.3667\pm0.0027$ & $0.3936\pm0.0022$ \\
			\midrule
			\multirow{5}{*}{ETTm2}
			& 96  & 0.163 & 0.245 & 0.164 & 0.249 & 0.166 & 0.250 & $0.1642\pm0.0017$ & $0.2480\pm0.0029$ \\
			& 192 & 0.226 & 0.288 & 0.228 & 0.293 & 0.228 & 0.293 & $0.2272\pm0.0009$ & $0.2911\pm0.0028$ \\
			& 336 & 0.286 & 0.326 & 0.293 & 0.334 & 0.294 & 0.333 & $0.2910\pm0.0042$ & $0.3309\pm0.0039$ \\
			& 720 & 0.385 & 0.387 & 0.389 & 0.392 & 0.387 & 0.392 & $0.3869\pm0.0017$ & $0.3906\pm0.0030$ \\
			& Avg & 0.265 & 0.312 & 0.268 & 0.317 & 0.269 & 0.317 & $0.2673\pm0.0020$ & $0.3151\pm0.0031$ \\
			\midrule
			\multirow{5}{*}{Electricity}
			& 96  & 0.135 & 0.230 & 0.135 & 0.230 & 0.135 & 0.230 & $0.1352\pm0.0002$ & $0.2300\pm0.0002$ \\
			& 192 & 0.152 & 0.245 & 0.152 & 0.246 & 0.152 & 0.246 & $0.1520\pm0.0001$ & $0.2456\pm0.0005$ \\
			& 336 & 0.169 & 0.265 & 0.169 & 0.265 & 0.169 & 0.265 & $0.1690\pm0.0000$ & $0.2649\pm0.0000$ \\
			& 720 & 0.210 & 0.301 & 0.209 & 0.299 & 0.212 & 0.302 & $0.2102\pm0.0014$ & $0.3005\pm0.0013$ \\
			& Avg & 0.167 & 0.260 & 0.166 & 0.260 & 0.167 & 0.261 & $0.1666\pm0.0004$ & $0.2603\pm0.0002$ \\
			\midrule
			\multirow{5}{*}{Solar}
			& 96  & 0.177 & 0.246 & 0.185 & 0.241 & 0.191 & 0.246 & $0.1843\pm0.0067$ & $0.2443\pm0.0027$ \\
			& 192 & 0.200 & 0.255 & 0.201 & 0.256 & 0.209 & 0.256 & $0.2036\pm0.0048$ & $0.2557\pm0.0008$ \\
			& 336 & 0.205 & 0.252 & 0.210 & 0.258 & 0.202 & 0.252 & $0.2056\pm0.0038$ & $0.2541\pm0.0038$ \\
			& 720 & 0.226 & 0.260 & 0.238 & 0.279 & 0.228 & 0.266 & $0.2307\pm0.0068$ & $0.2687\pm0.0098$ \\
			& Avg & 0.202 & 0.253 & 0.209 & 0.259 & 0.207 & 0.255 & $0.2060\pm0.0034$ & $0.2557\pm0.0028$ \\
			\midrule
			\multirow{5}{*}{Weather}
			& 96  & 0.156 & 0.202 & 0.157 & 0.203 & 0.156 & 0.202 & $0.1561\pm0.0004$ & $0.2024\pm0.0008$ \\
			& 192 & 0.204 & 0.246 & 0.205 & 0.247 & 0.204 & 0.247 & $0.2043\pm0.0007$ & $0.2467\pm0.0006$ \\
			& 336 & 0.261 & 0.289 & 0.262 & 0.290 & 0.263 & 0.290 & $0.2620\pm0.0009$ & $0.2895\pm0.0004$ \\
			& 720 & 0.343 & 0.344 & 0.343 & 0.343 & 0.343 & 0.343 & $0.3432\pm0.0002$ & $0.3435\pm0.0004$ \\
			& Avg & 0.241 & 0.270 & 0.242 & 0.271 & 0.241 & 0.270 & $0.2414\pm0.0004$ & $0.2705\pm0.0003$ \\
			\midrule
			\multirow{5}{*}{PEMS03}
			& 12  & 0.064 & 0.169 & 0.060 & 0.162 & 0.060 & 0.162 & $0.0611\pm0.0025$ & $0.1645\pm0.0039$ \\
			& 24  & 0.083 & 0.194 & 0.076 & 0.184 & 0.076 & 0.183 & $0.0784\pm0.0040$ & $0.1870\pm0.0061$ \\
			& 48  & 0.114 & 0.224 & 0.107 & 0.218 & 0.105 & 0.216 & $0.1085\pm0.0048$ & $0.2194\pm0.0041$ \\
			& 96  & 0.156 & 0.261 & 0.134 & 0.243 & 0.135 & 0.245 & $0.1417\pm0.0124$ & $0.2497\pm0.0098$ \\
			& Avg & 0.104 & 0.212 & 0.094 & 0.202 & 0.094 & 0.202 & $0.0974\pm0.0059$ & $0.2051\pm0.0059$ \\
			\midrule
			\multirow{5}{*}{PEMS04}
			& 12  & 0.069 & 0.171 & 0.068 & 0.170 & 0.068 & 0.171 & $0.0684\pm0.0005$ & $0.1707\pm0.0003$ \\
			& 24  & 0.083 & 0.190 & 0.080 & 0.187 & 0.080 & 0.188 & $0.0812\pm0.0016$ & $0.1884\pm0.0014$ \\
			& 48  & 0.106 & 0.217 & 0.101 & 0.214 & 0.099 & 0.211 & $0.1017\pm0.0038$ & $0.2140\pm0.0029$ \\
			& 96  & 0.132 & 0.244 & 0.124 & 0.239 & 0.123 & 0.238 & $0.1261\pm0.0051$ & $0.2404\pm0.0032$ \\
			& Avg & 0.098 & 0.206 & 0.093 & 0.203 & 0.092 & 0.202 & $0.0944\pm0.0028$ & $0.2034\pm0.0019$ \\
			\midrule
			\multirow{5}{*}{PEMS07}
			& 12  & 0.054 & 0.149 & 0.054 & 0.148 & 0.054 & 0.148 & $0.0539\pm0.0001$ & $0.1485\pm0.0004$ \\
			& 24  & 0.069 & 0.169 & 0.068 & 0.168 & 0.068 & 0.167 & $0.0686\pm0.0003$ & $0.1681\pm0.0008$ \\
			& 48  & 0.097 & 0.196 & 0.090 & 0.193 & 0.091 & 0.194 & $0.0925\pm0.0039$ & $0.1941\pm0.0017$ \\
			& 96  & 0.130 & 0.237 & 0.117 & 0.216 & 0.112 & 0.212 & $0.1194\pm0.0095$ & $0.2218\pm0.0133$ \\
			& Avg & 0.088 & 0.188 & 0.082 & 0.181 & 0.081 & 0.180 & $0.0836\pm0.0034$ & $0.1831\pm0.0040$ \\
			\midrule
			\multirow{5}{*}{PEMS08}
			& 12  & 0.077 & 0.172 & 0.074 & 0.171 & 0.074 & 0.175 & $0.0748\pm0.0019$ & $0.1729\pm0.0022$ \\
			& 24  & 0.099 & 0.197 & 0.095 & 0.195 & 0.096 & 0.194 & $0.0967\pm0.0021$ & $0.1951\pm0.0016$ \\
			& 48  & 0.141 & 0.233 & 0.142 & 0.228 & 0.143 & 0.228 & $0.1420\pm0.0010$ & $0.2296\pm0.0029$ \\
			& 96  & 0.185 & 0.261 & 0.184 & 0.259 & 0.184 & 0.258 & $0.1843\pm0.0007$ & $0.2595\pm0.0014$ \\
			& Avg & 0.126 & 0.216 & 0.124 & 0.213 & 0.124 & 0.214 & $0.1244\pm0.0010$ & $0.2143\pm0.0013$ \\
			\bottomrule
		\end{tabular}%
	}
\end{table*}

\subsection{Visualization}

\begin{figure*}[htbp]
	\centering
	\begin{subfigure}[t]{0.48\textwidth}
		\centering
		\includegraphics[width=\linewidth]{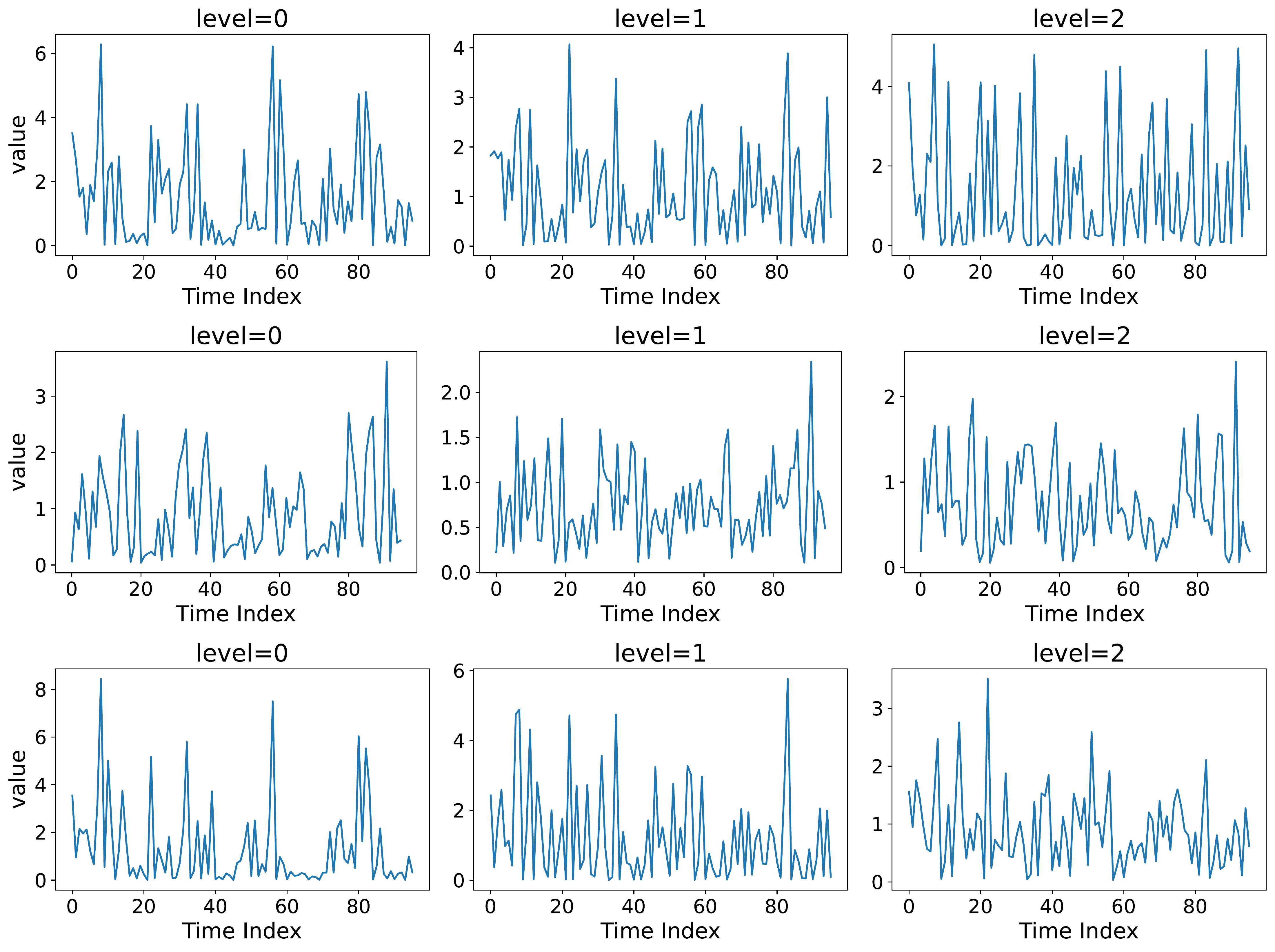}
		\caption{ETTh1.}
		\label{fig:hfin_vl}
	\end{subfigure}\hfill
	\begin{subfigure}[t]{0.48\textwidth}
		\centering
		\includegraphics[width=\linewidth]{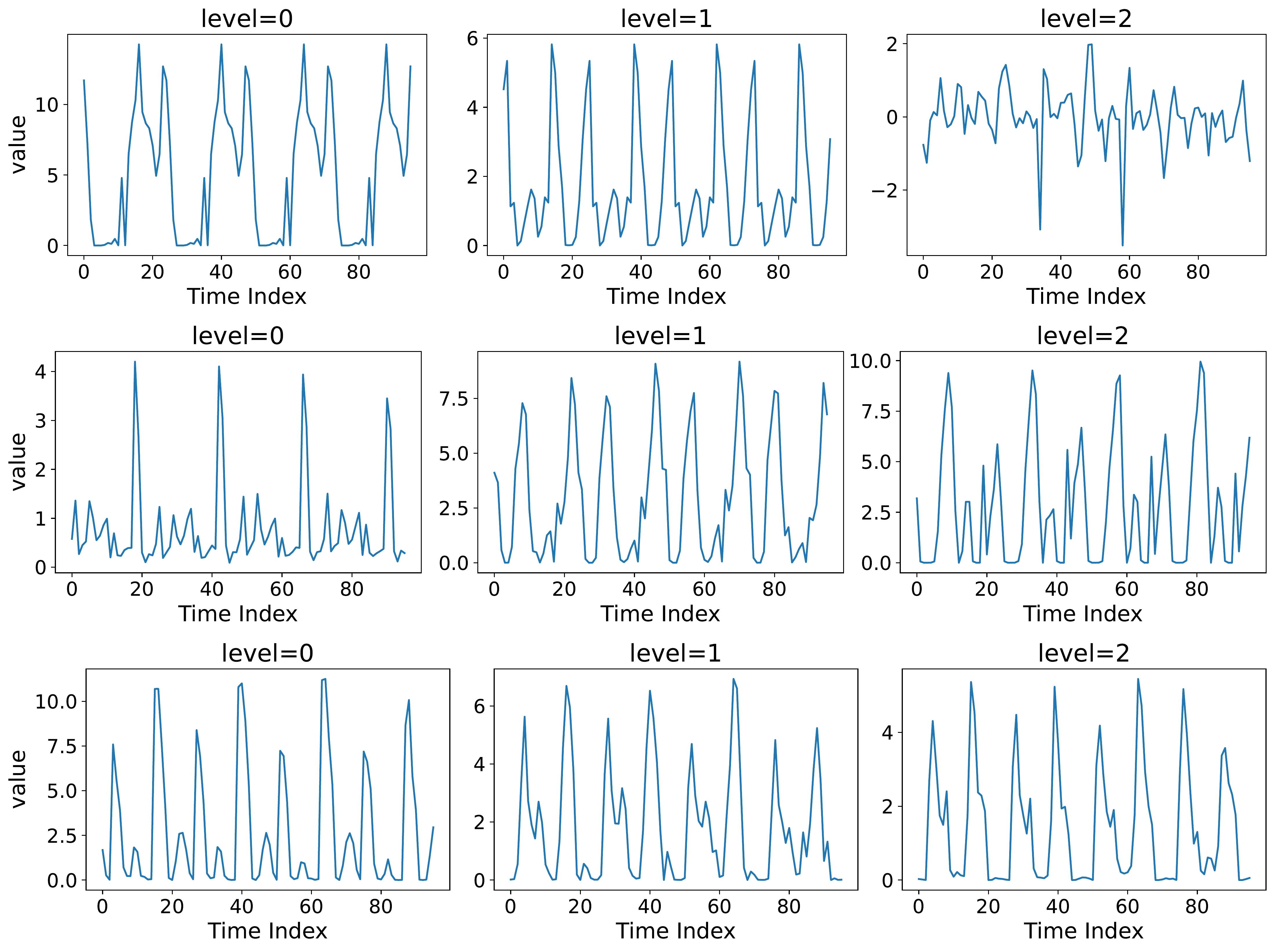}
		\caption{Electricity.}
		\label{fig:hfin_ve}
	\end{subfigure}
	
	\vspace{2pt}
	\begin{subfigure}[t]{0.48\textwidth}
		\centering
		\includegraphics[width=\linewidth]{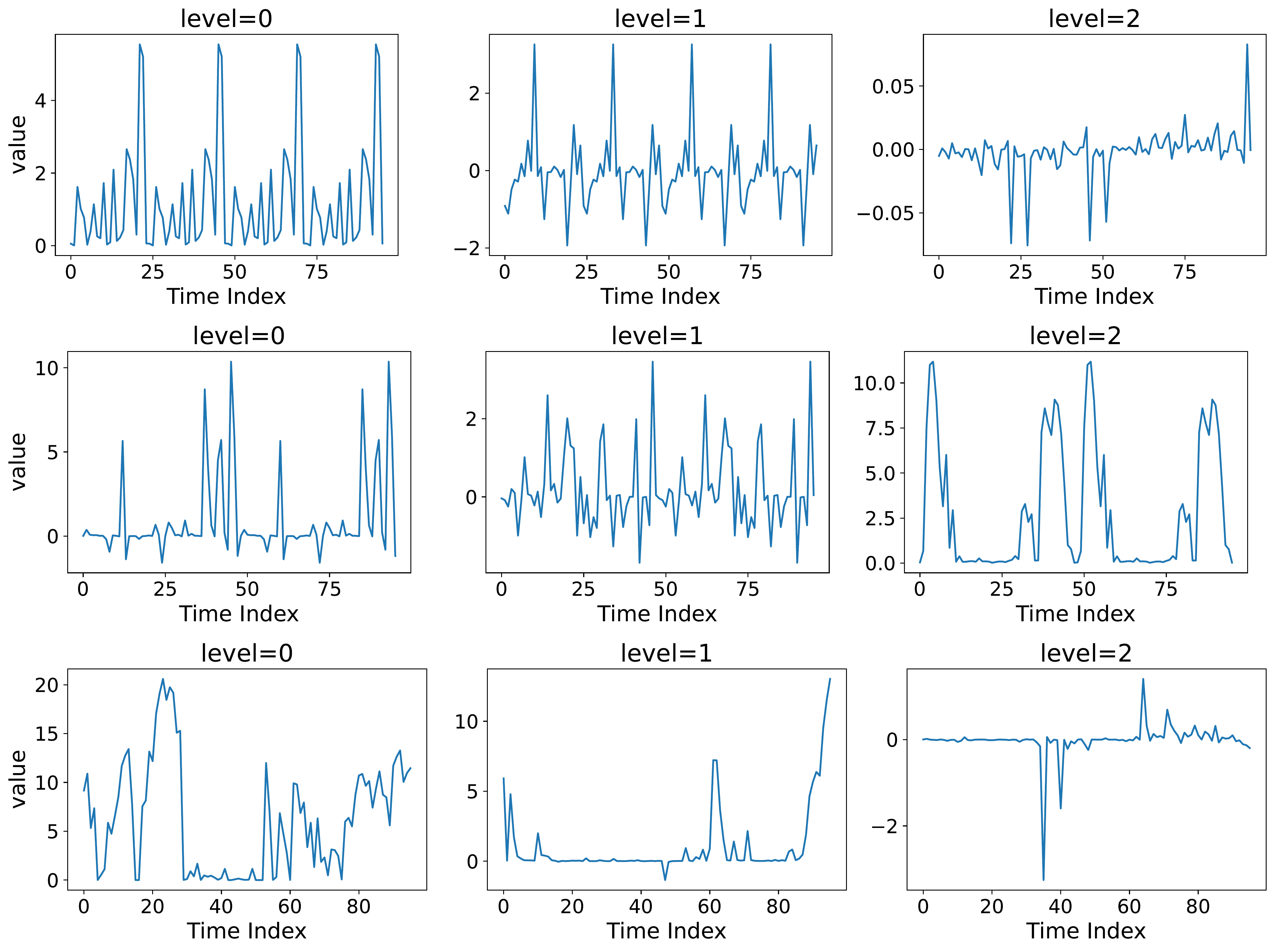}
		\caption{ETTm1.}
		\label{fig:hfin_ettm1}
	\end{subfigure}\hfill
	\begin{subfigure}[t]{0.48\textwidth}
		\centering
		\includegraphics[width=\linewidth]{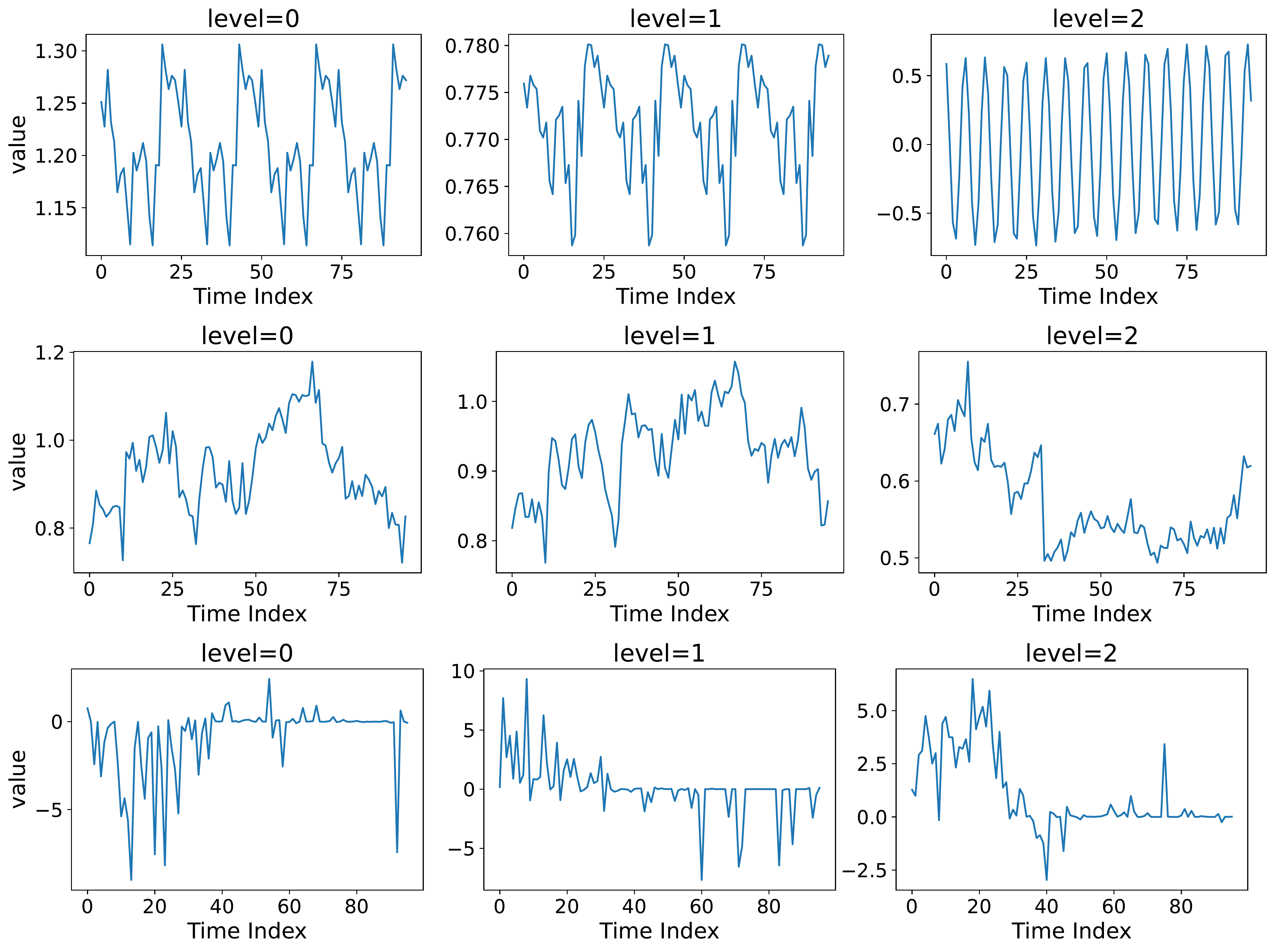}
		\caption{Weather.}
		\label{fig:w}
	\end{subfigure}
	\caption{Components produced by the NSF structured path at three
		decomposition levels on four representative datasets. The selected examples show recurring-looking
		variation together with changes in envelope and timing across decomposition
		levels. }
	\label{fig:hfin_vertical_concat}
\end{figure*}

Fig.~\ref{fig:hfin_vertical_concat} visualizes components assigned to the
structured NSF path at three decomposition levels. In the selected examples,
several components contain recurring-looking motifs together with changes in
envelope, timing, and variation across decomposition levels. In these examples,
earlier levels show relatively faster local fluctuations, whereas later levels
show relatively slower variation.

\end{document}